\documentclass[letterpaper,journal]{IEEEtran}

\usepackage[T1]{fontenc}
\usepackage[protrusion=true,expansion=true]{microtype}
\usepackage[nocompress]{cite}
\usepackage{amsmath,amssymb,amsthm}
\usepackage{graphicx}
\usepackage{multirow}
\usepackage{booktabs}
\usepackage{xspace}
\usepackage{enumitem}
\usepackage{xcolor}
\usepackage{url}
\usepackage{algorithm}
\usepackage{algpseudocode}
\algrenewcommand\algorithmiccomment[1]{\hfill{\color{black!55}#1}}
\algrenewcommand\alglinenumber[1]{\footnotesize #1}
\newcommand{\Stage}[1]{\Statex\hspace*{-1.3em}\textit{#1}}
\newcommand{\Step}{\State\hspace*{0.8em}}
\usepackage[hidelinks]{hyperref}
\usepackage{xurl}

\usepackage{amsmath,amsfonts,bm}

\def\figref#1{figure~\ref{#1}}

\def\secref#1{section~\ref{#1}}

\def\eqref#1{equation~\ref{#1}}

\def\1{\bm{1}}

\DeclareMathAlphabet{\mathsfit}{\encodingdefault}{\sfdefault}{m}{sl}
\SetMathAlphabet{\mathsfit}{bold}{\encodingdefault}{\sfdefault}{bx}{n}

\newcommand{\citep}{\cite}

\theoremstyle{plain}
\newtheorem{theorem}{Theorem}

\theoremstyle{definition}

\makeatletter
  {\endtrivlist\@endpefalse}
\makeatother
\def\squareforqed{\hbox{\rlap{$\sqcap$}$\sqcup$}}
\def\qed{\ifmmode\squareforqed\else{\unskip\nobreak\hfil
\penalty50\hskip1em\null\nobreak\hfil\squareforqed
\parfillskip=0pt\finalhyphendemerits=0\endgraf}\fi}

\makeatletter
\newcounter{subfigure}[figure]
\renewcommand{\thesubfigure}{(\alph{subfigure})}
\renewcommand{\p@subfigure}{\the\numexpr\value{figure}+1\relax}
\newenvironment{subfigure}[2][t]
  {\begin{minipage}[#1]{#2}\centering
   \renewcommand{\caption}[1]{\par\vskip3pt\footnotesize\leavevmode\refstepcounter{subfigure}\thesubfigure~##1\par}}
  {\end{minipage}}
\makeatother

\newcommand\tabref[1]{Table~\ref{#1}}
\renewcommand\secref[1]{Section~\ref{#1}}
\renewcommand\figref[1]{Fig.~\ref{#1}}
\newcommand\appref[1]{Appendix~\ref{#1}}
\newcommand\equref[1]{Eq.~(\ref{#1})}
\newcommand\thmref[1]{Theorem~\ref{#1}}
\newcommand\lemmaref[1]{Lemma~\ref{#1}}

\newcommand\corref[1]{Corollary~\ref{#1}}

\newcommand\secsref[2]{Sections~\ref{#1} and~\ref{#2}}

\newcommand\tabsref[2]{Tables~\ref{#1} and~\ref{#2}}

\newcommand{\fakeparagraph}[1]{\vspace{1mm}\noindent\textbf{#1.}}
\newcommand{\takeaway}[1]{\par\smallskip\noindent\colorbox{black!6}{\parbox{\dimexpr\columnwidth-2\fboxsep\relax}{\textbf{Takeaway.} #1}}\par\smallskip}

\newcommand{\sysplus}{PhaseFormer+\xspace}
\newcommand{\codeurl}{https://github.com/neumyor/PhaseFormer}

\definecolor{secondcolor}{RGB}{0,90,160}
\newcommand{\best}[1]{\textcolor{red}{\textbf{#1}}}
\newcommand{\second}[1]{\textcolor{secondcolor}{\underline{#1}}}

\newcommand{\one}{\mathbf 1}

\begin{document}

\title{PhaseFormer+: A Unified Phase-Aligned View of Periodicity and Trend for Efficient Time-Series Forecasting}

\author{Yiming Niu,
        Jinliang Deng,
        Jingcai Guo,~\IEEEmembership{Senior Member,~IEEE,}
        Hao Wang,
        Xiaofeng Zhu,~\IEEEmembership{Fellow,~IEEE,}
        and Yongxin Tong,~\IEEEmembership{Senior Member,~IEEE}
\IEEEcompsocitemizethanks{\IEEEcompsocthanksitem Y. Niu, J. Deng, and Y. Tong are with the School of Computer Science and Engineering, Beihang University, Beijing, China, and the Beijing Key Laboratory of AI-Native Data System, Beijing, China. E-mail: \{yimingniu, dengjinliang, yxtong\}@buaa.edu.cn
\IEEEcompsocthanksitem J. Guo is with the Department of Computing, The Hong Kong Polytechnic University, Hong Kong, China. E-mail: jc-jingcai.guo@polyu.edu.hk
\IEEEcompsocthanksitem H. Wang is with the School of Computer Science and Technology, University of Science and Technology of China, Hefei, China, and the State Key Laboratory of Cognitive Intelligence, Hefei, China. E-mail: wanghao3@ustc.edu.cn
\IEEEcompsocthanksitem X. Zhu is with the School of Computer Science and Technology, Hainan University, Haikou, China. E-mail: zhuxf@hainanu.edu.cn
\IEEEcompsocthanksitem J. Deng and Y. Tong are the corresponding authors.
\IEEEcompsocthanksitem Appendices and S-numbered items are in the supplementary material.
\IEEEcompsocthanksitem This article extends our ICLR 2026 conference paper ``PhaseFormer: From Patches to Phases for Efficient and Effective Time Series Forecasting''~\citep{niu2026phaseformer}; new material is summarized at the end of \secref{sec:intro}.}}

\markboth{Niu \MakeLowercase{\textit{et al.}}: PhaseFormer+: A Unified Phase-Aligned View of Periodicity and Trend for Efficient Time-Series Forecasting}%
{Niu \MakeLowercase{\textit{et al.}}: PhaseFormer+: A Unified Phase-Aligned View of Periodicity and Trend for Efficient Time-Series Forecasting}

\makeatletter
\def\ps@IEEEtitlepagestyle{%
  \def\@oddhead{\hbox{}\@IEEEheaderstyle\parbox[b]{\dimexpr\textwidth-1.5em\relax}{\scriptsize\raggedright This work has been submitted to the IEEE for possible publication. Copyright may be transferred without notice, after which this version may no longer be accessible.}\hfil\thepage}%
  \let\@evenhead\@oddhead\def\@oddfoot{}\def\@evenfoot{}}
\makeatother
\maketitle

\begin{abstract}
Recent advances in efficient time series forecasting have largely 
relied on exploiting the low-dimensional structure of periodicity, 
with considerably less attention paid to that of trend evolution.
While periodic pattern estimation and trend extrapolation pose 
distinct predictive problems, we show that phase alignment provides 
a common representation for exploiting their respective 
low-dimensional structures.
Building on this insight, we propose \sysplus{}, which organizes 
a time series along the cycle and phase dimensions, yielding 
phase tokens that expose periodic redundancy and a level token 
that captures cycle-level evolution.
This representation enables a lightweight phase pathway for 
estimating recurring patterns and an anchored low-rank trend 
pathway for extrapolating evolving levels, with their complementary 
forecasts integrated through a learnable gate.
Our theoretical analysis establishes the statistical advantages 
of cross-phase aggregation, characterizes the structural effects 
of period folding, and explains the benefits of low-rank trend 
estimation and the interplay between level and shape prediction 
in gated fusion.
Evaluated against twelve baselines on nine benchmarks, \sysplus{} 
achieves the lowest average mean squared error (MSE) on all nine, 
using only $1/417$ of the parameters and 99.9\% fewer FLOPs than 
PatchTST on Traffic at horizon 96.
Relative to PhaseFormer, \sysplus{} reduces MSE by 3.2\% across 
36 forecasting settings, with reductions of 3.6\% and 3.3\% 
in trend and periodic errors, respectively.
\end{abstract}


\section{Introduction}
\label{sec:intro}

\begin{figure*}[t]
\centering
\includegraphics[width=\textwidth]{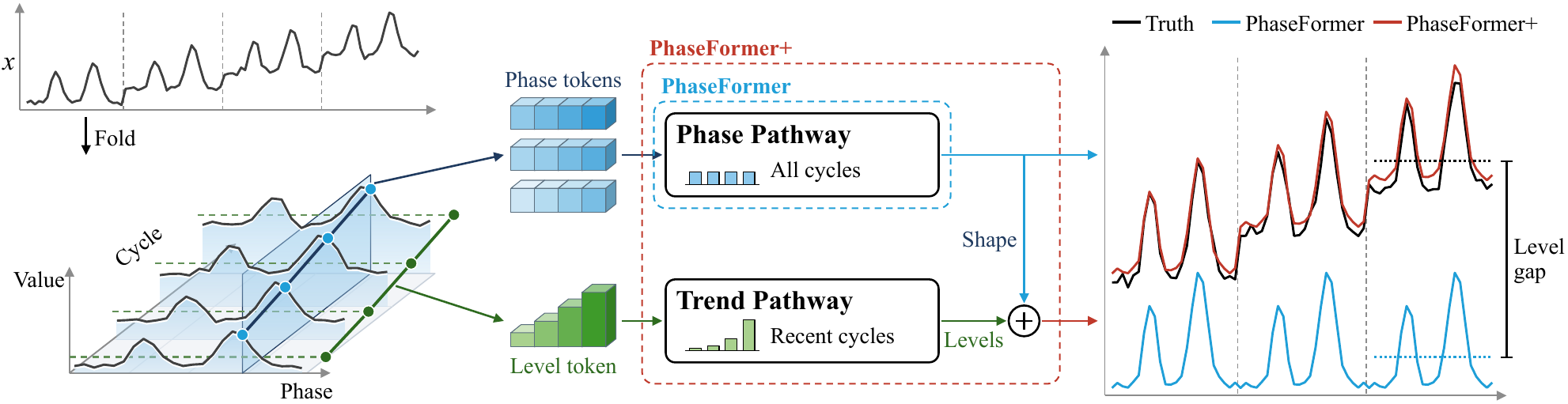}
\caption{Conceptual comparison of PhaseFormer and \sysplus. Folding a window into cycles yields phase tokens and a level token. PhaseFormer forecasts with the phase pathway alone and misses the forecast level; \sysplus adds a trend pathway that weights the recent cycles of the level token and fuses its levels with the shapes from the phase pathway.}
\label{fig:intro}
\end{figure*}

\IEEEPARstart{T}{ime} series forecasting is critical for operational planning in energy management, intelligent transportation, and industrial and health monitoring~\citep{deng2026failures}, where forecasts must often be generated continuously across hundreds of variables and multiple horizons~\citep{wang2026survey}. 
Deep architectures have substantially improved forecasting accuracy~\citep{zhou2021informer,liu2021pyraformer,nie2023patchtst,liu2023itransformer,zhang2023crossformer}, while lightweight designs show that competitive performance is attainable at a fraction of the computational cost~\citep{fits2024,lin2026sparsetsf,huang2025timebase,deng2024parsimony}. 
However, compact models fail to match heavier architectures consistently across benchmarks with varying balances of periodicity and trend.

Lightweight forecasting models often build on the low-dimensional structure of time series. Representative methods rely on compact frequency-domain representations~\citep{fits2024}, sparse cross-cycle modeling~\citep{lin2024sparsetsf}, or low-dimensional basis expansions~\citep{huang2025timebase} to cut parameter and computation costs. A common source of their efficiency is the redundancy of 
recurring temporal patterns, which enables accurate prediction 
with limited model capacity.

Our previous work, PhaseFormer~\citep{niu2026phaseformer}, 
exploits this redundancy through phase-aligned representations. 
By grouping observations at matching phases across successive 
cycles, PhaseFormer reveals the low-dimensional structure of 
periodicity and models it through compact phase tokens and 
lightweight cross-phase interactions, with theoretical 
guarantees on subspace stability under specified structural 
conditions. A broader challenge for periodicity-driven forecasting arises when recurring patterns coexist with evolving trends.
In PhaseFormer, for instance, each phase token contains both
periodic shapes and evolving cycle levels.
These two components favor different temporal weightings:
recurring shapes benefit from aggregating observations across
many cycles, whereas drifting levels rely more heavily on
recent cycles (\figref{fig:intro}).
Exploiting periodic redundancy alone may therefore leave
the predictive information in trend evolution underutilized.

Decomposition-based forecasters have demonstrated the benefits
of modeling periodicity and trend separately, but often rely
on complex architectures~\citep{wu2021autoformer,timemixer24,
oreshkin2020nbeats} or full-dimensional linear
mappings~\citep{zeng2023dlinear}.
Even architecturally simple linear models can incur substantial
parameter and computational costs as the look-back length
and forecasting horizon increase.
These observations raise a central question:
can the distinct low-dimensional structures of periodicity
and trend be exploited within a shared representation
to achieve both accurate and efficient forecasting?

In this work, we develop \sysplus to jointly exploit the
low-dimensional structures of periodicity and trend through
phase alignment.
The cycle--phase layout provides a common representation for
both structures (\figref{fig:intro}): phase tokens align
observations at corresponding phases across cycles, while
the level token captures cycle-level evolution through
cross-phase aggregation.
Building on PhaseFormer's routed phase pathway, we introduce
a compact trend pathway that encodes historical cycle levels
into a low-dimensional state and extrapolates future level
variations relative to the last cycle level using
fixed or learned horizon bases.
A learnable gate integrates the complementary forecasts
from the two pathways.
We establish the statistical foundations of these designs
in \secref{sec:motivations}.

We evaluate \sysplus across nine benchmarks and four horizons, pairing overall accuracy and efficiency comparisons with orthogonal decompositions into trend and periodic error. \sysplus achieves the lowest average MSE on all nine benchmarks, while using fewer FLOPs than SparseTSF on eight datasets at horizon 96. Relative to the Transformer baselines it outperforms, the efficiency gap is substantial; on Traffic at horizon 96, \sysplus uses 18.2K parameters (417 times fewer than PatchTST) and 99.9\% fewer FLOPs while achieving lower forecasting error (\secref{sec:exp_results}).

Our main contributions are summarized as follows:
\begin{enumerate}
    \item We develop \sysplus to jointly model periodic recurrence and cycle-level evolution within a shared phase-aligned representation, combining a routed phase pathway with an anchored low-rank trend pathway supporting fixed or learned horizon bases and a learnable fusion gate (\secref{sec:method}).
    \item We establish a statistical theory for dual-pathway phase-aligned forecasting (\secref{sec:motivations}), showing why cross-phase level aggregation, anchored low-rank trend estimation, and gated fusion lower estimation risk and resolve the level--shape conflict in the shared predictor.
    \item Across nine benchmarks and 36 settings, \sysplus achieves state-of-the-art accuracy at lightweight cost, lowers both trend and periodic errors over PhaseFormer, and outperforms plug-in trend branches and forecast-aware normalizations (\secref{sec:exp}).
\end{enumerate}

\fakeparagraph{Relation to the conference version}
This article substantially extends our conference paper~\citep{niu2026phaseformer}, which modeled periodicity with phase tokens and the phase pathway, in three directions:
\begin{itemize}
\item \emph{A phase-aligned statistical theory} (\secref{sec:motivations}): Beyond the periodic subspace stability of the conference paper, we develop a unified theory of the irreducible excess risk of phase-restricted forecasters, low-rank and anchored level forecasting, and the cost of parameter sharing in gated fusion.
\item \emph{Unified dual-pathway modeling of periodicity and trend} (\secref{subsec:phase-representation}, \secsref{sec:ext_level}{sec:ext_init}): \sysplus resolves level--shape entanglement within the shared phase-aligned representation, improving trend and periodic accuracy at minimal extra cost.
\item \emph{Expanded benchmarks and mechanism-level evaluation} (\secref{sec:exp}): We add two datasets, four baselines, trend--periodic error decompositions, comparisons with plug-in trend branches and normalizations, ablations, and sensitivity studies.
\end{itemize}

\section{Related Work}
\label{sec:related}

We review decomposition and normalization models and then tokenization, including cross-cycle models.

\fakeparagraph{Decomposition in time series forecasting} Decomposing a series into interpretable parts has a long tradition, from the trend, seasonal, and remainder components of STL~\citep{cleveland1990stl} to Holt--Winters forecasting~\citep{holt2004forecasting,winters1960forecasting,hyndman2021fpp3}, whose multiplicative form scales the seasonal component with the level, and to ES-RNN~\citep{smyl2020hybrid}, which forecasts a series with a recurrent network after removing its smoothed level and seasonality. Deep forecasters incorporate this split directly into the network. Autoformer~\citep{wu2021autoformer} separates a moving-average trend from a seasonal part inside every layer and models the seasonal part with auto-correlation; FEDformer~\citep{zhou2022fedformer} extends this design with a mixture of moving averages and frequency-domain attention. TimeMixer~\citep{timemixer24} decomposes the series at several scales and mixes the seasonal and trend parts across scales. DLinear~\citep{zeng2023dlinear} applies one linear map to each part, CycleNet~\citep{lin2024cyclenet} learns one recurrent cycle per channel and forecasts the residual, and xPatch~\citep{xpatch2025} forecasts the seasonal and trend parts of an exponential moving average split with a patch-based convolutional stream and an MLP stream. Other architectures parameterize the trend explicitly: N-BEATS~\citep{oreshkin2020nbeats} expands the forecast in polynomial trend and Fourier seasonal bases, NHITS~\citep{challu2023nhits} interpolates it over the horizon from coefficients forecast at several rates, ETSformer~\citep{woo2022etsformer} extrapolates a level and a damped growth by exponential smoothing, and BasisFormer~\citep{ni2023basisformer} weights learned smooth bases by cross-attention. SCNN~\citep{deng2024disentangling} and its parsimonious successor SSCNN~\citep{deng2024parsimony} disentangle long-term, seasonal, and short-term structured components and model each with a light module. Normalization methods instead factor out window statistics. RevIN~\citep{kim2021reversible} removes the mean and standard deviation of the window and restores them on the forecast, and Non-stationary Transformers~\citep{nonstationarytrans2022} also feed them into attention; both assume that the horizon keeps the statistics of the window. Dish-TS~\citep{fan2023dishts} forecasts one level for the whole horizon, SAN~\citep{liu2023san} normalizes each slice of the window by its own mean and standard deviation and forecasts those of every future slice with a separately trained MLP, and FAN~\citep{ye2024fan} forecasts the dominant Fourier components of the window with an MLP and leaves the remainder to the backbone. Beyond the input, DisenTS~\citep{liu2026disents} assigns distinct channel evolving patterns to separate forecasters, and DILATE~\citep{leguen2023deep} separates shape and timing errors in its training criterion. These methods share the premise that different components of a series should not be learned in one undifferentiated representation. However, additive decomposition along time leaves residual entanglement either to heavy networks (Autoformer, FEDformer, TimeMixer) or to linear maps with limited capacity (DLinear).

\fakeparagraph{Tokenization for time series forecasting}
Tokenization converts a raw time series into a sequence of tokens for the forecaster.
Few existing schemes address the mixing of different temporal structures within a token: periodicity, trend, and local fluctuations are combined in the same token, forcing deeper and larger networks to separate them in later layers. Informer~\citep{zhou2021informer}, Pyraformer~\citep{liu2021pyraformer}, Autoformer, and FEDformer embed every time step, iTransformer~\citep{liu2023itransformer} embeds the whole series of a variable, and FreTS~\citep{FreTS2023} maps the series to the frequency domain before its MLPs. PatchTST~\citep{nie2023patchtst}, Crossformer~\citep{zhang2023crossformer}, and PITS~\citep{PITS2024} take patches of consecutive values; because a patch is cut from the window at an arbitrary phase of the cycle, phase and shape are entangled in the same patch, and its subspace shifts when cycle shapes change (\thmref{thm:stability}), which deep attention or MLP layers must compensate for. TimesNet~\citep{wu2023timesnet} folds a series by its dominant periods, similar to \sysplus, but processes the folded tensors with deep two-dimensional convolutions; PDF~\citep{dai2024pdf} and WITRAN~\citep{jia2023witran} likewise arrange the series by period in two dimensions and apply deeper convolutional, attention, or recurrent modules. Cross-cycle models rely on period folding to keep model size small: SparseTSF~\citep{lin2024sparsetsf,lin2026sparsetsf} forecasts each phase with one shared linear map, TQNet~\citep{lin2025tqnet} queries the channels with periodically shifted learnable vectors, and TimeBase~\citep{huang2025timebase} forecasts a few basis components of cycle-length segments; none provides a dedicated pathway for trend modeling. \sysplus folds the series by its phase length $P$ into a two-dimensional phase-aligned representation whose columns form the phase tokens and whose row means form the level token. Separating periodicity and trend into these two token types keeps each in a low-dimensional subspace, enabling compact predictors for both. Unlike SAN, which forecasts the slice statistics with an external MLP, \sysplus retains the level token in the same phase-aligned representation as the phase tokens and updates both jointly through a compact state (\secref{sec:exp_branches}).

\begin{figure*}[t]
\centering
\includegraphics[width=\textwidth]{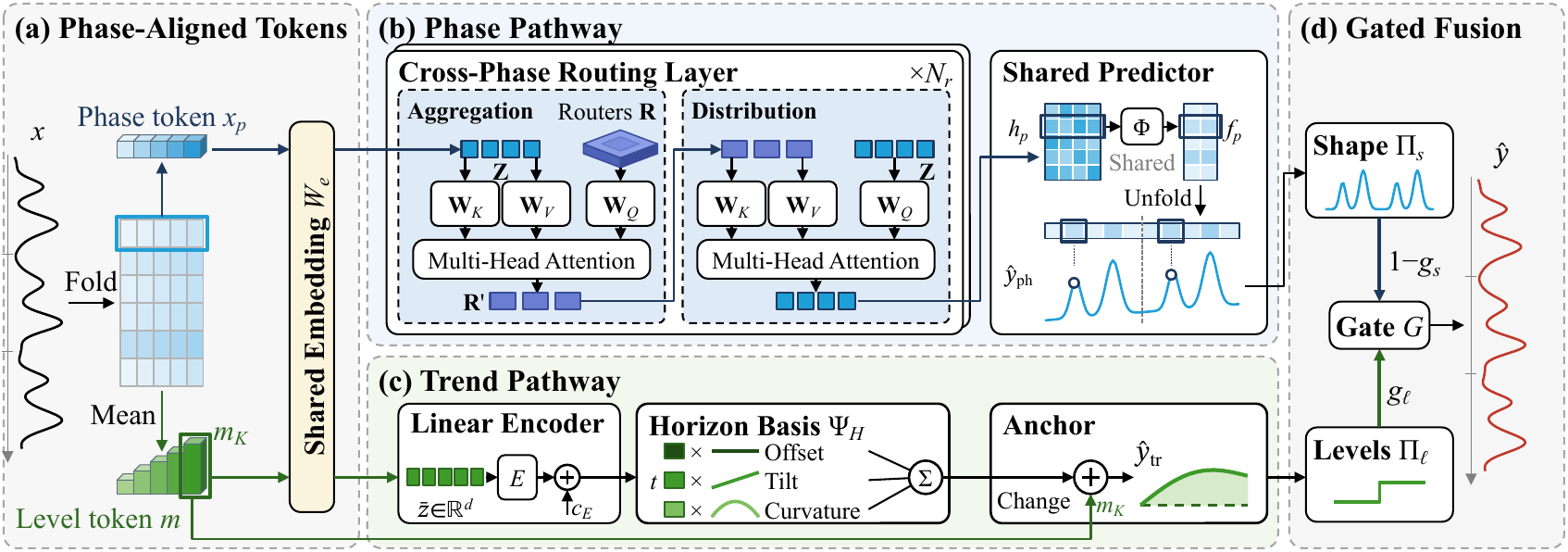}
\caption{Overview of \sysplus. (a)~Folding the window gives one phase token per phase and one level token, and one shared embedding maps both. (b)~The phase pathway forecasts from the phase tokens with cross-phase routing and a shared predictor. (c)~The trend pathway encodes the level token into a low-dimensional state and decodes it onto a basis over the horizon. (d)~One gate fuses the two forecasts, with separate weights on the cycle levels and on the cycle shapes. Positional embeddings and residual blocks are omitted.}
\label{fig:la_overview}
\end{figure*}

\section{Methodology}
\label{sec:method}

As illustrated in \figref{fig:la_overview}, \sysplus jointly
models periodicity and trend within a shared phase-aligned
representation. It first organizes the input series along the
cycle and phase dimensions to construct phase tokens and a
level token (\secref{subsec:phase-representation}).
The phase pathway models recurring patterns through
lightweight cross-phase routing and a shared predictor
(\secref{subsec:phase-network}), while the trend pathway
encodes historical cycle levels into a low-dimensional state
and predicts future level changes relative to the last
cycle level (\secref{sec:ext_level}).
Finally, one learnable gate integrates the complementary
predictions of cycle shapes and cycle levels into the final
forecast (\secref{sec:ext_init}), followed by a complexity
comparison with representative baselines (\secref{sec:complexity}).
Algorithm~\ref{alg:forward} lists the full forward pass.

\fakeparagraph{Problem formulation and normalization}
Given a multivariate time series with $n_{\mathrm{ch}}$
channels, the forecasting task is to predict the next $H$
observations from a look-back window of length $L$.
Following the channel-independent paradigm~\citep{nie2023patchtst,lin2024sparsetsf},
\sysplus applies its phase and trend pathways to each channel
separately, while allowing the fusion gate to adapt per channel
when needed. We omit the channel index where clear and denote
the input window and forecasting target by
$x_{\mathrm{o}}\in\mathbb R^L$ and $y_{\mathrm{o}}\in\mathbb R^H$.

Following~\citep{kim2021reversible}, we normalize each input
window by its mean $\mu=\tfrac{1}{L}\one^\top x_{\mathrm{o}}$
and standard deviation $\sigma$, and restore the predicted
sequence to its original scale at the output:
\begin{equation}
x=\frac{x_{\mathrm{o}}-\mu\one}{\sigma},\qquad
\hat y_{\mathrm{o}}=\mu\one+\sigma\hat y.
\label{eq:revin}
\end{equation}
Here, $x$ and $\hat y$ denote the normalized input and forecast.
Window-level normalization removes static offset and scale shifts
across windows, but it cannot track levels that drift across the
look-back window and into the horizon. Unless otherwise stated,
the formulation below uses normalized quantities.

\subsection{Phase-Aligned Representation}
\label{subsec:phase-representation}

\sysplus builds a common representation for periodicity and trend
by organizing the series along the cycle and phase dimensions.
Given a fold phase length $P$, we reshape the normalized window
$x\in\mathbb R^L$ into $K=L/P$ contiguous cycles of length $P$,
yielding the phase-aligned matrix $X\in\mathbb R^{K\times P}$:
\begin{equation}
X_{k,p}=x_{(k-1)P+p},\qquad k=1,\dots,K,\; p=1,\dots,P,
\label{eq:fold}
\end{equation}
where rows correspond to cycles and columns to phases. In all our
benchmark settings, $P$ divides both $L$ and $H$
(\appref{app:la_config}), so the input window and horizon contain
$K=L/P$ and $K'=H/P$ complete cycles. When $P\nmid L$, we
circularly pad the look-back window to $\lceil L/P\rceil P$ steps
before folding to keep phases aligned.

\fakeparagraph{Phase tokens and level token}
From the folded matrix $X$, we derive two token types. Each
column forms a \emph{phase token}:
\begin{equation}
x_p=X_{:,p}\in\mathbb R^K,\qquad p=1,\ldots,P,
\label{eq:phase_token}
\end{equation}
which aligns observations at phase $p$ across successive cycles and
exposes recurring patterns. To capture changes in the overall level
across cycles, we average $X$ across phases into a \emph{level token}:
\begin{equation}
m=\frac{1}{P}X\one_P\in\mathbb R^K,
\label{eq:level_token}
\end{equation}
whose $k$-th entry $m_k=\tfrac{1}{P}\sum_{p=1}^P X_{k,p}$ is the
mean level of cycle $k$. Subtracting the cycle levels from each
row splits $X$ orthogonally along the phase dimension into cycle
levels and mean-centered cycle shapes:
\begin{equation}
X = m\one_P^\top + C,
\label{eq:trend_periodic}
\end{equation}
where $C=X-m\one_P^\top\in\mathbb R^{K\times P}$ satisfies
$C\one_P=0$ and has columns $c_p=x_p-m$. Each phase token
$x_p=m+c_p$ thus contains both the recurring shape $c_p$ and the
evolving cycle level $m$, whereas the level token aggregates
across all $P$ phases to isolate cycle levels while averaging out
phase-specific noise (\secref{sec:mot_tokens}). On hourly data
with $L=720$ and $P=24$, for example, $X$ covers $K=30$ days: the
phase token $x_p$ collects the values at hour $p$ over these days,
the level token $m$ holds the $30$ daily means, and a horizon of
$H=96$ spans $K'=4$ future days.

\fakeparagraph{Choice of phase length}
We set $P$ to the dominant period $P_0$ of the series, such as
$P=24$ on hourly data. On sub-hourly data, $P_0$ is large
($96$ for 15-minute and $144$ for 10-minute data), and a
$720$-step window holds only $7$ or $5$ cycles. We then fold with
a divisor $P$ of $P_0$ ($P=24$ gives $K=30$). Each phase column
still returns to the same position of the period every $P_0$
steps, whereas a non-divisor delays this return and leaves fewer
repetitions in the window (\appref{app:proof_folding}).

\fakeparagraph{Shared affine embedding}
Because phase tokens $x_p\in\mathbb R^K$ and the level token
$m\in\mathbb R^K$ live in the same cycle-indexed space, one
shared affine map projects both into $\mathbb R^d$:
\begin{equation}
z_p=W_ex_p+b_e,\qquad
\bar{z}=W_em+b_e,
\label{eq:token_embedding}
\end{equation}
where $W_e\in\mathbb R^{d\times K}$ and $b_e\in\mathbb R^d$ are
learnable parameters. By linearity, the embedded level token is
the exact mean of the embedded phase tokens:
\begin{equation}
\bar{z}=\frac{1}{P}\sum_{p=1}^{P}z_p.
\label{eq:embedded_level}
\end{equation}
Sharing $(W_e,b_e)$ avoids a separate $O(Kd)$ trend input
projection and lets the level token reuse the cycle weightings
learned across phases. Stacking the embedded phase tokens into
$\mathbf{Z}=[z_1,\dots,z_P]^\top\in\mathbb R^{P\times d}$ and
taking their mean $\bar{z}\in\mathbb R^d$ supplies the inputs to
the phase and trend pathways.

\subsection{Phase Pathway}
\label{subsec:phase-network}

The phase pathway models periodic recurrence from the embedded
phase tokens $\mathbf{Z}\in\mathbb R^{P\times d}$. Each token
holds the history of one phase, and dependencies among phases
carry additional information for forecasting: adjacent and
harmonic phases vary together across a cycle. The pathway
therefore stacks $N_r$ cross-phase routing
layers followed by a shared linear predictor
(\figref{fig:la_overview}(b)).

\fakeparagraph{Cross-phase routing}
Recurring patterns confine phase tokens to a low-dimensional
subspace (\secref{sec:mot_stability}, \thmref{thm:stability}), so
cross-phase interactions can be mediated through a small set of
$M$ learnable routers ($M\ll P$)~\citep{jaegle2021perceiver,zhang2023crossformer}.
To encode the relative position of each phase within a cycle, we
add learnable positional embeddings
$\mathbf{P}_{\mathrm{pos}}\in\mathbb R^{P\times d}$ to
$\mathbf{Z}$:
\begin{equation}
\mathbf{U}^{(0)} = \mathbf{Z} + \mathbf{P}_{\mathrm{pos}} \in \mathbb R^{P\times d}.
\label{eq:pos_embed}
\end{equation}

Each routing layer $l\in\{1,\dots,N_r\}$ maintains $M$ learnable
router vectors $\mathbf{R}^{(l)}\in\mathbb R^{M\times d}$ and
performs two stages of multi-head cross-attention
($\mathrm{MHA}$): routers first aggregate information from all
$P$ phase tokens, and the updated routers then distribute context
back to each phase:
\begin{equation}
\begin{aligned}
\mathbf{R}'^{(l)} &= \mathrm{MHA}^{(l)}_{\mathrm{agg}}\!\big(\mathbf{R}^{(l)},\,\mathbf{U}^{(l-1)},\,\mathbf{U}^{(l-1)}\big),\\
\mathbf{Z}_{\mathrm{attn}}^{(l)} &= \mathrm{MHA}^{(l)}_{\mathrm{dist}}\!\big(\mathbf{U}^{(l-1)},\,\mathbf{R}'^{(l)},\,\mathbf{R}'^{(l)}\big),
\end{aligned}
\label{eq:cross_phase_routing}
\end{equation}
where the three arguments of $\mathrm{MHA}$ denote queries, keys,
and values. Mediating interaction through $M$ routers reduces
cross-phase attention cost from $O(P^2 d)$ to $O(MPd)$.

The attention output is combined with the layer input via a
residual connection and LayerNorm, followed by a position-wise
two-layer MLP with a second residual connection and LayerNorm:
\begin{equation}
\begin{aligned}
\mathbf{V}^{(l)} &= \mathrm{LayerNorm}\!\big(\mathbf{U}^{(l-1)} + \mathbf{Z}_{\mathrm{attn}}^{(l)}\big),\\
\mathbf{H}^{(l)} &= \mathrm{LayerNorm}\!\big(\mathbf{V}^{(l)} + \mathrm{MLP}^{(l)}(\mathbf{V}^{(l)})\big).
\end{aligned}
\label{eq:routing_block}
\end{equation}
When $N_r>1$, each intermediate layer ($l<N_r$) passes into the
next through a residual re-embedding that projects each phase
representation back through the $K$-dimensional cycle space and
re-embeds it to $\mathbb R^d$ with LayerNorm:
\begin{equation}
\mathbf{U}^{(l)} = \mathbf{H}^{(l)} + \mathrm{ReEmbed}^{(l)}\!\big(\mathbf{H}^{(l)}\big).
\label{eq:reembed}
\end{equation}
After $N_r$ layers, the $p$-th row of $\mathbf{H}^{(N_r)}$ gives
the contextualized representation $h_p\in\mathbb R^d$ of phase
$p$.

\fakeparagraph{Shared predictor}
Because every phase token faces the same task of mapping its
cycle history and routed context to $K'$ future cycle values, one
affine predictor is shared across all $P$ phases and channels:
\begin{equation}
f_p=\Phi h_p+c_\Phi\in\mathbb R^{K'},\qquad p=1,\dots,P,
\label{eq:predictor}
\end{equation}
where $\Phi\in\mathbb R^{K'\times d}$ and
$c_\Phi\in\mathbb R^{K'}$ are learnable parameters. Unfolding $[f_1,\dots,f_P]\in\mathbb R^{K'\times P}$
row by row in chronological order produces the phase forecast
$\hat y_{\mathrm{ph}}\in\mathbb R^H$.
By mediating cross-phase interactions through a few routers and
sharing the predictor across phases, the phase pathway exploits
periodic structure at small computational and parameter cost.

\subsection{Trend Pathway}
\label{sec:ext_level}

Complementing the phase pathway, the trend pathway models
cycle-level evolution. To exploit the low-dimensional structure of
trends, it compresses the embedded level token into a compact state
and predicts future level changes relative to the last cycle level
(\figref{fig:la_overview}(c)).

\fakeparagraph{Low-dimensional trend encoding}
Historical cycle levels vary along a few principal directions
(\secref{sec:mot_stability}), so a linear encoder compresses the
embedded level token $\bar z\in\mathbb R^d$ into an
$r$-dimensional trend state ($r\le 8$):
\begin{equation}
t=E\bar z+c_E\in\mathbb R^r,
\label{eq:trend_state}
\end{equation}
where $E\in\mathbb R^{r\times d}$ and $c_E\in\mathbb R^r$ are
learnable parameters. Since $\bar z=W_em+b_e$, each entry of $t$
is an affine combination of historical cycle levels, so the trend
state summarizes level variations through a few learned
projections with $O(rd)$ weights instead of the $O(rL)$ of a
raw-window encoder (\thmref{thm:trend_stat}).

\fakeparagraph{Anchored trend decoding}
When the series level drifts over time, the last cycle level
$m_K$ serves as a direct local reference under both
natural-period folding ($P=P_0$) and divisor folding
($P\mid P_0$). We anchor the trend forecast at $m_K$ and predict
only the future deviation $\Delta\hat y_{\mathrm{tr}}\in\mathbb R^H$
relative to it. Anchoring supplies the local level directly,
leaving the rank-$r$ bottleneck to model future changes.
With its decoder initialized to zero, the trend pathway starts from
the flat forecast $m_K\one_H$ (\thmref{thm:trend_stat}).

To further exploit the low-dimensional structure of level changes,
we represent $\Delta\hat y_{\mathrm{tr}}$ in a basis of $q$
temporal functions over the horizon:
\begin{equation}
\Delta\hat y_{\mathrm{tr}}
=\sum_{j=1}^{q}a_j\psi_j
=\Psi_H a,
\label{eq:trend_basis}
\end{equation}
where $\Psi_H=[\psi_1,\ldots,\psi_q]\in\mathbb R^{H\times q}$ is
the horizon basis and $a\in\mathbb R^q$ holds the basis
coefficients, so forecasting $H$ future values reduces to
estimating $q$ coefficients. Predicting $a=\Gamma t+c_\Gamma$ via an affine map
($\Gamma\in\mathbb R^{q\times r}$, $c_\Gamma\in\mathbb R^q$) and
adding the anchor gives the trend forecast:
\begin{equation}
\hat y_{\mathrm{tr}}
=m_K\one_H+\Psi_H(\Gamma t+c_\Gamma).
\label{eq:trend_forecast}
\end{equation}

\fakeparagraph{Fixed and learned bases}
Level changes over a horizon are usually smooth, so the
\emph{fixed} basis sets $q=r=3$ and takes as the columns of
$\Psi_H$ the Legendre polynomials
\begin{equation}
\tilde\psi_0(\xi)=1,\quad
\tilde\psi_1(\xi)=\xi,\quad
\tilde\psi_2(\xi)=\tfrac{1}{2}(3\xi^2-1),
\label{eq:legendre_basis}
\end{equation}
evaluated on a uniform grid $\xi\in[-1,1]$ over the $H$ horizon
steps and orthogonalized. They describe the offset, slope, and
curvature of the level change, the state has one dimension per
profile, and the decoder has only $qr+q=12$ parameters,
independent of $H$.

However, level changes are not always smooth: under divisor
folding a cycle spans only part of a day, so the level token of
sub-hourly data also rises and falls within each day, and long
horizons span weekly changes. For such cases, a \emph{learned}
variant replaces $\Psi_H(\Gamma t+c_\Gamma)$ with a learnable affine
map of $t$:
\begin{equation}
\hat y_{\mathrm{tr}}=m_K\one_H+\Psi_H t+c_{\mathrm{tr}},
\label{eq:trend_learned}
\end{equation}
where $\Psi_H\in\mathbb R^{H\times r}$ and
$c_{\mathrm{tr}}\in\mathbb R^H$ are learned, at $O(rH)$
parameters. Both instantiations express the anchored horizon change
in a rank-at-most-$r$ subspace (\thmref{thm:trend_stat}), trading the
polynomial smoothness prior for extra flexibility when needed
(\secref{sec:exp_phase}).

\begin{table*}[t]
\centering
\caption{Architectural and per-channel complexity comparison with representative forecasting models ($L$: look-back length, $H$: horizon, $P$: phase or patch length, $K=L/P$, $K'=H/P$, $N_p$: patch count, $M$: routers, $d$: latent width, $r$: trend state dimension, $r_b$: TimeBase basis count, $N_r$/$N_l$: layers). Parameters are for channel-shared backbones; \sysplus adds at most $2n_{\mathrm{ch}}$ gate scalars ($2$ when shared) and $O(r(d+H))$ learned-basis or $O(rd)$ fixed-basis trend weights.}
\label{tab:arch_comparison}
\footnotesize
\setlength{\tabcolsep}{3.0pt}
\begin{tabular}{@{}l@{\hspace{5pt}}l@{\hspace{5pt}}l@{\hspace{5pt}}l@{\hspace{5pt}}l@{}}
\toprule
Model & Tokens & Trend modeling & Time / channel & Parameters (backbone) \\
\midrule
DLinear~\citep{zeng2023dlinear} & Raw steps & Moving avg.\ + linear & $O(LH)$ & $O(LH)$ \\
PatchTST~\citep{nie2023patchtst} & Patches ($N_p$) & None (RevIN) & $O(N_l(N_p^2 d{+}N_p d^2){+}N_p d H)$ & $O(N_l d^2{+}N_p d H)$ \\
SparseTSF~\citep{lin2024sparsetsf} & Phases ($P$) & None (window norm) & $O(L K')$ & $O(K K')$ \\
TimeBase~\citep{huang2025timebase} & Segments ($K$) & Shared segment basis & $O(r_b(L{+}H){+}r_b K K')$ & $O(P r_b{+}K K')$ \\
PhaseFormer~\citep{niu2026phaseformer} & Phases ($P$) & None (RevIN) & $O(N_r((P{+}M)d^2{+}MPd){+}d(L{+}H))$ & $O(N_r(d^2{+}Md){+}d(P{+}K{+}K'))$ \\
\sysplus (ours) & Phases ($P$)+level & Anchored low-rank+gate & $O(N_r((P{+}M)d^2{+}MPd){+}d(L{+}H))$ & $O(N_r(d^2{+}Md){+}d(P{+}K{+}K'){+}rH)$ \\
\bottomrule
\end{tabular}
\end{table*}

\subsection{Gated Fusion}
\label{sec:ext_init}

The phase and trend pathways produce complementary forecasts
$\hat y_{\mathrm{ph}},\hat y_{\mathrm{tr}}\in\mathbb R^H$ for
recurring cycle shapes and evolving cycle levels, so we take the
cycle shapes from the phase forecast and the cycle levels from the
trend forecast. Over a horizon
of $K'$ complete cycles ($H=K'P$), these two components occupy
orthogonal subspaces.

\fakeparagraph{Orthogonal level--shape decomposition}
Define the cycle-level averaging projector
$\Pi_\ell\in\mathbb R^{H\times H}$ and its complementary
cycle-shape projector $\Pi_s\in\mathbb R^{H\times H}$:
\begin{equation}
\Pi_\ell = I_{K'}\otimes\tfrac{1}{P}\one_P\one_P^\top,
\qquad
\Pi_s = I_H - \Pi_\ell.
\label{eq:projections}
\end{equation}
Applying $\Pi_\ell$ replaces every entry of a forecast vector
$v\in\mathbb R^H$ with its $P$-step cycle mean, while $\Pi_s$
extracts the mean-centered within-cycle shape. Because $\Pi_\ell$
and $\Pi_s$ are symmetric idempotent projectors satisfying
$\Pi_\ell+\Pi_s=I_H$ and $\Pi_\ell\Pi_s=0$, the forecasting MSE
splits additively:
\begin{equation}
\tfrac{1}{H}\|\hat y-y\|_2^2
= \tfrac{1}{H}\|\Pi_\ell(\hat y-y)\|_2^2
+ \tfrac{1}{H}\|\Pi_s(\hat y-y)\|_2^2.
\label{eq:error_split}
\end{equation}

\fakeparagraph{One learnable gate across subspaces}
We integrate $\hat y_{\mathrm{ph}}$ and $\hat y_{\mathrm{tr}}$
through one learnable gate $G$ with separate weights on cycle
levels and cycle shapes:
\begin{equation}
\hat y=(I_H-G)\hat y_{\mathrm{ph}}+G\hat y_{\mathrm{tr}},\qquad
G=g_\ell\Pi_\ell+g_s\Pi_s,
\label{eq:fusion}
\end{equation}
where $g_\ell=\operatorname{sigmoid}(\omega)$ and
$g_s=\operatorname{sigmoid}(\omega+\omega_\Delta)$ lie in
$(0,1)$, and $(\omega,\omega_\Delta)$ are learnable logits
independent of the input window. Each channel has its own gate
($2n_{\mathrm{ch}}$ parameters in total), or all channels share
one ($2$ parameters). Expanding \equref{eq:fusion} with
$\Pi_\ell+\Pi_s=I_H$ yields four terms:
\begin{equation}
\begin{aligned}
\hat y={}&(1-g_s)\Pi_s(\hat y_{\mathrm{ph}})
+g_\ell\Pi_\ell(\hat y_{\mathrm{tr}})\\
&+(1-g_\ell)\Pi_\ell(\hat y_{\mathrm{ph}})
+g_s\Pi_s(\hat y_{\mathrm{tr}}).
\end{aligned}
\label{eq:fusion_terms}
\end{equation}
The first two terms form the primary paths in
\figref{fig:la_overview}(d), drawing cycle shapes from the phase
pathway and cycle levels from the trend pathway. The remaining
two terms let the phase pathway retain a share of cycle levels
when drift is mild and let the trend basis contribute smooth
within-cycle tilt and curvature to the cycle shapes.

\fakeparagraph{Relation to PhaseFormer}
Setting $g_\ell=g_s=0$ in \equref{eq:fusion} gives
$\hat y=\hat y_{\mathrm{ph}}$, the forecast of
PhaseFormer~\citep{niu2026phaseformer}, so \sysplus contains
PhaseFormer as a special case. A small $g_\ell$ keeps the forecast
close to PhaseFormer when levels barely drift, and a large
$g_\ell$ hands the cycle levels to the trend pathway when they
drift.

\begin{algorithm}[t]
\caption{Forward pass of \sysplus for one channel}
\label{alg:forward}
\begin{algorithmic}[1]
\Stage{Tokens}
\Step Normalize $x=(x_{\mathrm{o}}-\mu\one)/\sigma$ \Comment{(\ref{eq:revin})}
\Step Fold $x$ into $X\in\mathbb R^{K\times P}$ \Comment{(\ref{eq:fold})}
\Step Tokens $x_p=X_{:,p}$ and $m=\tfrac1P X\one_P$ \Comment{(\ref{eq:phase_token}), (\ref{eq:level_token})}
\Step Embed $z_p=W_ex_p+b_e$ and $\bar z$ \Comment{(\ref{eq:token_embedding})}
\Stage{Phase pathway}
\Step Route $\mathbf Z+\mathbf P_{\mathrm{pos}}$ through $N_r$ layers \Comment{(\ref{eq:pos_embed})--(\ref{eq:reembed})}
\Step Predict $f_p=\Phi h_p+c_\Phi$, unfold into $\hat y_{\mathrm{ph}}$ \Comment{(\ref{eq:predictor})}
\Stage{Trend pathway}
\Step Encode $t=E\bar z+c_E$ \Comment{(\ref{eq:trend_state})}
\Step Decode $\hat y_{\mathrm{tr}}=m_K\one_H+\Delta\hat y_{\mathrm{tr}}(t)$ \Comment{(\ref{eq:trend_forecast})/(\ref{eq:trend_learned})}
\Stage{Gated fusion}
\Step Fuse $\hat y=(I_H-G)\hat y_{\mathrm{ph}}+G\hat y_{\mathrm{tr}}$ \Comment{(\ref{eq:fusion})}
\Step Denormalize $\hat y_{\mathrm{o}}=\mu\one+\sigma\hat y$ \Comment{(\ref{eq:revin})}
\end{algorithmic}
\end{algorithm}

\fakeparagraph{Separate level and shape weights}
The phase pathway reads out the levels and the shapes of all future
cycles through one shared predictor $\Phi$ (\equref{eq:predictor}).
A single weight on the whole forecast cannot hand the cycle levels
to the trend pathway without also handing it the cycle shapes.
Separate weights can: $g_\ell$ approaches $1$ once the trend pathway
tracks the levels, while $g_s$ stays small, so $\Phi$ is
left to fit the shapes (\secref{sec:mot_routing}); tying
the two weights raises MSE by 1.7\% (\secref{sec:exp_components}). Both
weights start at $g_0$ ($\omega=\operatorname{logit}(g_0)$,
$\omega_\Delta=0$), so training begins from a blend of PhaseFormer
and the anchor forecast $m_K\one_H$ and then learns the two weights
from data.
Applying $\Pi_\ell$ only takes segment means rather than a product
with an $H\times H$ matrix, so the fusion costs $O(H)$ time. The fused forecast $\hat y$ is then restored to the
original scale by \equref{eq:revin}.

\subsection{Complexity Analysis and Comparison}
\label{sec:complexity}

Because both pathways operate on low-dimensional structures,
\sysplus keeps computational and parameter costs small. For each
channel, the shared embedding requires $O(PKd)=O(Ld)$ time. Each
routing layer executes two cross-attention stages in
\[
O\big((P+M)d^2+MPd\big)
\]
time, followed by the position-wise MLP and
re-embedding in $O(Pd^2)$ time (plus $O(PKd)$ for intermediate
re-embeddings when $N_r>1$), and the shared predictor takes
$O(PdK')=O(Hd)$ time. In the trend pathway, averaging the $P$
embedded phase tokens into $\bar z$ takes $O(Pd)$ time, encoding
into $t\in\mathbb R^r$ takes $O(rd)$ time, and decoding and
fusing take $O(rH)$ time (or $O(qH)$ with $q=3$ for the fixed
basis). The trend pathway adds $O(r(d+H))$ parameters in the
learned form (or $O(r(d+q))$ in the fixed form, independent of
$H$), and the gate adds at most $2n_{\mathrm{ch}}$ parameters
across $n_{\mathrm{ch}}$ channels.

Summing over the $N_r$ routing layers and substituting $K=L/P$
and $K'=H/P$, the per-channel time complexity of \sysplus is
\begin{equation}
O\Big(N_r\big((P+M)d^2 + M P d\big)
+ d(L+H)\Big),
\label{eq:complexity}
\end{equation}
where the $O(Pd+r(d+H))$ trend cost ($r\le 8$) is absorbed by
$d(L+H)$ (and for fixed $N_r\le 3$, the intermediate
re-embedding cost $O((N_r-1)Ld)$ is likewise absorbed). As
summarized in \tabref{tab:arch_comparison}, \sysplus matches the
asymptotic time complexity of PhaseFormer, avoiding the
$O(N_p^2 d + N_p d H)$ scaling of PatchTST and the $O(LH)$
parameter growth of DLinear. With small fixed $M$, $d$, and $r$
(\secref{sec:mot_stability}), total cost scales linearly with
$L$, $H$, and $n_{\mathrm{ch}}$.

\begin{figure*}[t]
\centering
\begin{subfigure}[t]{0.49\textwidth}
\includegraphics[width=\linewidth]{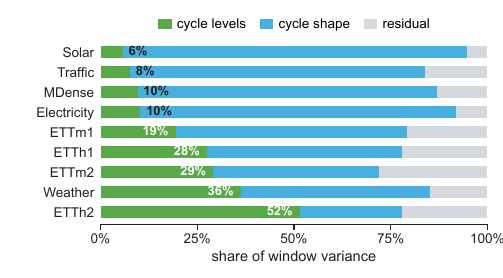}
\caption{Share of window variance.}
\label{fig:token_energy_a}
\end{subfigure}\hfill
\begin{subfigure}[t]{0.49\textwidth}
\includegraphics[width=\linewidth]{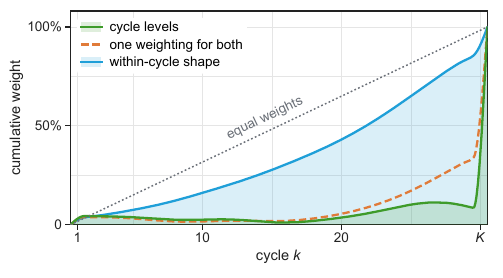}
\caption{Learned temporal weights on ETTh2.}
\label{fig:token_energy_b}
\end{subfigure}
\caption{Cycle levels and shapes have different structure and conflicting temporal requirements. (a)~Mean share of the window variance carried by the cycle levels $m$, the leading component of the cycle shape, and the residual, under the natural daily period. (b)~Cumulative weights of least-squares forecasters on ETTh2 ($H=96$). Levels need sharp recency weighting, while shapes need uniform averaging over history.}
\label{fig:token_energy}
\end{figure*}

\section{Theoretical Analysis}
\label{sec:motivations}

This section analyzes three core design choices theoretically and empirically: explicit level extraction (\secref{sec:mot_tokens}), low-rank anchored trend modeling (\secref{sec:mot_stability}), and level--shape gated fusion under parameter sharing (\secref{sec:mot_routing}). Full proofs appear in \appref{app:theory_full}, and residual-spectrum diagnostics in \appref{app:residual_spectrum}.

\subsection{Disentangling Level and Shape Prediction}
\label{sec:mot_tokens}

\takeaway{Cycle levels and shapes favor distinct estimators.
Restricted access to cross-phase information incurs
irreducible excess risk, motivating explicit level
representation and disentangled prediction.}

Each phase token $x_p=m+c_p$ combines cycle-level evolution
with within-cycle shape variations (\equref{eq:trend_periodic}).
Under natural daily-period folding, cycle levels account for
6\%--52\% of the window variance (\figref{fig:token_energy_a}).
Despite their coexistence, levels and shapes have distinct
estimation requirements: stable shapes benefit from averaging
across historical cycles to suppress noise, whereas drifting
levels favor recent observations.
This distinction is evident on ETTh2 (\figref{fig:token_energy_b}),
where least-squares predictors concentrate level weights on
the latest cycle but distribute shape weights nearly uniformly.

Existing cross-cycle forecasters such as
SparseTSF~\citep{lin2024sparsetsf} model both structures
through a shared mechanism.
To analyze the statistical benefits of disentangling their
prediction, we consider an additive seasonal random-walk
model~\citep{winters1960forecasting}:
\begin{equation}
X_{k,p}=\ell_k+s_p+e_{k,p},
\qquad
\ell_k=\ell_{k-1}+\eta_k,
\label{eq:seasonal_model}
\end{equation}
where $s_p$ is a zero-mean periodic shape, and
$e_{k,p}\sim\mathcal N(0,\sigma_e^2)$ and
$\eta_k\sim\mathcal N(0,\tau^2)$ are independent noise and
level innovations; future cycles follow the same model.
Under natural-period folding ($P=P_0$),
\[
m_k=\ell_k+\bar e_k,\qquad
c_{k,p}=s_p+e_{k,p}-\bar e_k,
\]
with $\bar e_k=P^{-1}\sum_{p=1}^{P}e_{k,p}$.
Cross-phase aggregation removes the periodic shape and cuts
level noise variance to $\sigma_e^2/P$.
Let $u=\one_K/K$ denote uniform cycle weights.

\begin{theorem}[Optimal estimation and irreducible excess risk]
\label{thm:minimax}
Under~\equref{eq:seasonal_model} with $P=P_0$,
for all $P,K\geq 2$ and $\sigma_e,\tau>0$:
\begin{enumerate}[leftmargin=1.5em]
\item \emph{Optimal forecast.}
The optimal full-information forecast for phase $p$ is
\[
\hat y_p^*=b^\top m+u^\top c_p,
\]
where $b\in\mathbb R^K$ are the Kalman level weights, with $b_K>1/K$.

\item \emph{Irreducible excess risk.}
The minimax risk of predictors restricted to $(x_p,\mu)$
exceeds the full-information risk by at least
$\frac{\sigma_e^2(P-1)}{P^2}\|b-u\|_2^2>0$.
\end{enumerate}
\end{theorem}

Rewriting $\hat y_p^*=u^\top x_p+(b-u)^\top m$ shows that
optimal level estimation requires cross-phase information
whenever $b\neq u$, motivating the explicit level token $m$
(\equref{eq:level_token}) and dedicated trend pathway
(\secref{sec:ext_level}) within a shared phase-aligned
representation.

\subsection{Low-Dimensional Modeling of Periodicity and Trend}
\label{sec:mot_stability}

\takeaway{Both periodic shapes and level evolution exhibit
low-dimensional structures, enabling compact predictive
models. Low-rank modeling reduces estimation variance,
while anchoring at the last cycle level improves prediction
under sufficiently strong level drift.}

\begin{figure}[t]
\centering
\includegraphics[width=\linewidth]{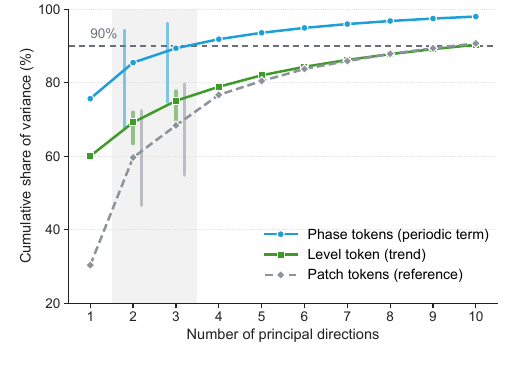}
\caption{Low-dimensional structure of phase tokens, patch
tokens, and the level token on the five hourly benchmarks
($P=24$, $K=30$).
Lines show the mean cumulative variance explained by
the leading principal components, with bars indicating
the min--max range across datasets.}
\label{fig:phase_token_comparison}
\end{figure}

Phase alignment exposes a compact representation of
periodic shapes: three principal components capture
75\%--96\% of the daily shape variance on the five hourly
benchmarks, compared with 55\%--80\% for patch tokens
(\figref{fig:phase_token_comparison}, \tabref{tab:low_dim}).
Moreover, the leading periodic subspace is stable
under structured perturbations:

\begin{theorem}[Perturbation stability of phase tokens~\citep{niu2026phaseformer}]
\label{thm:stability}
Under a shared within-cycle linear transformation $S$
with noise $N$, cycle deviations $\Xi$, and spectral
gap $\delta_{\min}$, the leading periodic subspace of
phase tokens rotates by at most
\[
O\left(
\frac{\|N\|_2+\|NS^\top\|_2+\|\Xi\|_2}
{\delta_{\min}}
\right),
\]
with zero rotation when $N=\Xi=0$.
Patch-token subspaces rotate by a fixed angle
$\Theta_0>0$ unless $S$ preserves their row space.
\end{theorem}

Cycle levels are also low-dimensional: three principal
components explain 68\%--78\% of the level-token variance
relative to $m_K$, and a rank-3 map from $m$ captures
88\%--99\% of the $m$-predictable future change from $m_K$
(\tabref{tab:residual_spectrum}).
This motivates compressing the historical window into the
level token $m\in\mathbb{R}^K$ ($K\ll L$), projecting
future level changes onto a rank-$r$ horizon basis
$\Psi_H\in\mathbb{R}^{H\times r}$, and anchoring the
forecast at $m_K$ as a local reference under level drift.
With $\rho=\tau^2/\sigma_e^2$ denoting the drift-to-noise
ratio in~\equref{eq:seasonal_model} (full statements and
proofs in \appref{app:proof_trend_stat}):

\begin{theorem}[Low-rank and anchored level forecasting]
\label{thm:trend_stat}
Given $n$ training windows:
\begin{enumerate}[leftmargin=1.5em]
\item \emph{Estimation variance.}
A full-window linear predictor has estimation variance
of order $(L-1)/n$, whereas a low-rank predictor on $m$
has variance of order $(K-1)/n$, at the cost of
bias from input compression and rank truncation.

\item \emph{Benefits of anchoring.}
Under~\equref{eq:seasonal_model}, shrinking the predictor
toward $m_K$ or zero yields the same estimation variance.
Anchoring yields lower prediction risk at initialization
iff $P\rho>\frac{6}{2K-1}$, and for every ridge penalty
when $P\rho\geq 2$.
\end{enumerate}
\end{theorem}

Part~1 establishes the bias--variance trade-off of compact
trend modeling.
For hourly data ($L=720$, $P=24$), the input-dimensional
ratio is $(K-1)/(L-1)\approx 4\%$; empirically, replacing
the low-dimensional trend state with a full-window linear predictor
raises MSE by 3.0\% (\secref{sec:exp_components}).
Part~2 characterizes when anchoring helps.
Here $P\rho=\tau^2/(\sigma_e^2/P)$ measures level drift
relative to post-aggregation observation noise; for $K=30$,
the initialization threshold is $\approx 0.10$, favoring
anchoring even under moderate drift.
Whereas zero-centered prediction defaults to the normalized
historical mean, anchored prediction starts from the last
cycle level $m_K$ and learns future deviations.
On real data, the fitted $P\rho$ exceeds this threshold by
an order of magnitude, and removing the anchor raises MSE
by 52.1\% on ETTh1-336 (\appref{app:ablation}).

\subsection{Decoupling Level and Shape Learning via Gated Fusion}
\label{sec:mot_routing}
\label{sec:mot_resolve}

\takeaway{The conflict between level and shape prediction
under parameter sharing may persist even with accurate
trend modeling. Level--shape gated fusion can
asymptotically eliminate this excess risk with minimal
additional parameters.}

Explicit level extraction divides the two pathways' roles
only partially: phase tokens still carry cycle levels, so
both pathways can predict levels. This redundancy entangles
levels and shapes in the shared predictor.
Writing the routed representation as $h_p=\bar h+\tilde h_p$
(cross-phase mean plus centered component), the $k$-th row
$\phi_k^\top$ of $\Phi$ (\equref{eq:predictor}) produces
both the phase-pathway level $\phi_k^\top\bar h+c_{\Phi,k}$
and shape $\phi_k^\top\tilde h_p$ for future cycle $k$.
Sharing $\phi_k$ incurs excess risk whenever the optimal
mappings conflict (\secref{sec:mot_tokens}), while separate
level and shape predictors add $O(K'd)$ parameters.

Since the trend pathway models cycle levels, gated fusion
(\equref{eq:fusion}) can hand level prediction over to it
with one extra scalar, leaving the shared predictor to shapes.
Because the gate scales the phase pathway's level and shape
outputs by $1-g_\ell$ and $1-g_s$ (\equref{eq:fusion_terms}),
setting $w_k=(1-g_s)\phi_k$ and $\beta_g=(1-g_\ell)/(1-g_s)$
on $(0,1)^2$ yields effective weights $\beta_g w_k$ for
levels and $w_k$ for shapes.
For cycle $k$, let $\phi^*_{\ell,k},\phi^*_{s,k}$ be the
optimal separate weights when jointly optimized with the
trend pathway, $\Sigma_{\ell,k},\Sigma_{s,k}$ the
covariances of residual features orthogonal to the trend
pathway, and
$\Delta_k=\phi^*_{s,k}-\phi^*_{\ell,k}$.

\begin{theorem}[Mitigating the cost of parameter sharing]
\label{thm:readout_decoupling}
When $\Phi$ and the trend pathway are jointly optimized at
fixed $(g_\ell,g_s)\in(0,1)^2$ under the conditions in
\appref{app:proof_readout_decoupling}, the excess risk over
separate predictors depends on $(g_\ell,g_s)$ solely through
$\beta_g=(1-g_\ell)/(1-g_s)$, denoted $\mathcal E(\beta_g)$:
\begin{enumerate}[leftmargin=1.5em]
\item \emph{Scalar-gate barrier.}
Under scalar gating ($g_\ell=g_s$, $\beta_g=1$),
\begin{equation}
\mathcal E(1)=\frac{1}{K'}\sum_{k=1}^{K'}
\Delta_k^\top
\big(\Sigma_{\ell,k}:\Sigma_{s,k}\big)\Delta_k,
\label{eq:scalar_barrier}
\end{equation}
where $A:B=A(A+B)^+B$ is the parallel sum; $\mathcal E(1)>0$
if the optimal mappings conflict on shared informative
directions.

\item \emph{Quadratic attenuation under separate weights.}
If the trend pathway captures cycle levels
($\phi^*_{\ell,k}=0$ for all $k$), then
\[
\mathcal E(\beta_g)\leq
\frac{\beta_g^2}{K'}\sum_{k=1}^{K'}
\phi_{s,k}^{*\top}\Sigma_{\ell,k}\phi^*_{s,k},
\]
so $\mathcal E(\beta_g)=O(\beta_g^2)$ as $\beta_g\to 0$,
vanishing as $g_\ell\to 1^-$ at fixed $g_s\in(0,1)$ with
bounded weights.
\end{enumerate}
\end{theorem}

By Part~1 of \thmref{thm:readout_decoupling}, even when the trend pathway captures all cycle
levels ($\phi^*_{\ell,k}=0$), scalar gating cannot complete
the handover: the shared predictor must compromise shapes to
suppress its own level output, and raising the single gate
toward $1$ attenuates shapes as well.
By Part~2, separate weights complete it by driving
$g_\ell\to 1$ while keeping $g_s$ below $1$, so the excess
risk vanishes quadratically without disentangled
representations.
Empirically, tying both weights raises test MSE by 1.7\%
and degrades 29 of 36 settings, while per-channel gates
avoid the shared-gate penalty across heterogeneous channels
(\lemmaref{lem:gate_subopt}, \secsref{sec:exp_components}{sec:exp_phase}).
\begin{table*}[t]
\centering
\caption{
Main results for long-term forecasting.
The input length is $L=720$, and results are averaged over three seeds and over the horizons $H\in\{96,192,336,720\}$.
The best results are shown in \best{bold}, and the second-best in \second{underline}.
}
\label{tab:main_results}
\footnotesize
\setlength{\tabcolsep}{3.8pt}
\begin{tabular}{l|cc|cc|cc|cc|cc|cc|cc|cc|cc}
\hline
\multirow{2}{*}{Model}
& \multicolumn{2}{c|}{ETTh1}
& \multicolumn{2}{c|}{ETTh2}
& \multicolumn{2}{c|}{ETTm1}
& \multicolumn{2}{c|}{ETTm2}
& \multicolumn{2}{c|}{Electricity}
& \multicolumn{2}{c|}{Traffic}
& \multicolumn{2}{c|}{Weather}
& \multicolumn{2}{c|}{Solar}
& \multicolumn{2}{c}{MDense} \\
\cline{2-19}
 & MSE & MAE & MSE & MAE & MSE & MAE & MSE & MAE & MSE & MAE & MSE & MAE & MSE & MAE & MSE & MAE & MSE & MAE \\
\hline
\sysplus & \best{0.385} & \best{0.410} & \best{0.333} & \best{0.380} & \best{0.341} & \best{0.368} & \best{0.247} & \best{0.307} & \best{0.157} & \best{0.247} & \best{0.385} & \best{0.249} & \best{0.218} & \best{0.251} & \best{0.186} & \best{0.222} & \best{0.219} & \best{0.260} \\
PhaseFormer & 0.403 & \second{0.415} & 0.347 & 0.389 & \second{0.347} & \second{0.374} & 0.251 & 0.314 & 0.161 & 0.250 & \second{0.387} & \second{0.250} & 0.223 & 0.261 & 0.195 & 0.229 & 0.240 & 0.290 \\
\hline
PatchTST & 0.420 & 0.440 & 0.344 & 0.391 & 0.355 & 0.385 & 0.251 & 0.319 & 0.169 & 0.266 & 0.394 & 0.266 & 0.224 & 0.264 & 0.227 & 0.275 & 0.232 & 0.286 \\
iTransformer & 0.454 & 0.467 & 0.392 & 0.422 & 0.371 & 0.401 & 0.279 & 0.338 & 0.166 & 0.264 & 0.407 & 0.291 & 0.233 & 0.273 & 0.233 & 0.285 & 0.245 & 0.300 \\
Crossformer & 0.518 & 0.510 & 0.600 & 0.571 & 0.391 & 0.418 & 0.392 & 0.427 & 0.181 & 0.274 & 0.545 & 0.283 & 0.255 & 0.305 & 0.208 & 0.245 & \second{0.225} & \second{0.283} \\
FEDformer & 0.523 & 0.524 & 0.429 & 0.470 & 0.439 & 0.466 & 0.409 & 0.462 & 0.235 & 0.348 & 0.638 & 0.401 & 0.355 & 0.391 & 0.252 & 0.291 & 0.259 & 0.324 \\
TimeBase & \second{0.396} & \second{0.415} & 0.347 & 0.398 & 0.357 & 0.381 & 0.251 & 0.314 & 0.167 & 0.258 & 0.418 & 0.279 & \second{0.219} & 0.263 & 0.216 & 0.254 & 0.272 & 0.321 \\
SparseTSF & 0.407 & 0.419 & 0.344 & 0.387 & 0.362 & 0.384 & 0.253 & 0.317 & 0.168 & 0.264 & 0.414 & 0.280 & 0.244 & 0.286 & 0.216 & 0.264 & 0.250 & 0.296 \\
FITS & 0.417 & 0.431 & \second{0.334} & \second{0.382} & 0.359 & 0.382 & 0.252 & 0.314 & 0.172 & 0.266 & 0.426 & 0.291 & 0.245 & 0.286 & 0.229 & 0.279 & 0.363 & 0.408 \\
TimeMixer & 0.454 & 0.474 & 0.379 & 0.426 & 0.381 & 0.414 & 0.283 & 0.347 & 0.172 & 0.274 & 0.419 & 0.300 & 0.238 & 0.281 & 0.244 & 0.296 & 0.236 & 0.297 \\
CycleNet & 0.431 & 0.440 & 0.345 & 0.394 & 0.357 & 0.383 & \second{0.250} & 0.313 & \second{0.158} & 0.251 & 0.406 & 0.280 & 0.238 & 0.278 & 0.210 & 0.254 & 0.248 & 0.297 \\
DLinear & 0.440 & 0.450 & 0.496 & 0.478 & 0.360 & 0.385 & 0.267 & 0.333 & 0.160 & 0.258 & 0.413 & 0.289 & 0.239 & 0.290 & 0.217 & 0.278 & 0.258 & 0.319 \\
TimesNet & 0.500 & 0.496 & 0.442 & 0.458 & 0.499 & 0.464 & 0.308 & 0.358 & 0.202 & 0.305 & 0.623 & 0.332 & 0.256 & 0.294 & 0.218 & 0.296 & 0.251 & 0.302 \\
xPatch & 0.443 & 0.442 & 0.345 & 0.387 & 0.354 & 0.376 & 0.253 & \second{0.311} & \second{0.158} & \second{0.248} & 0.396 & 0.257 & 0.222 & \second{0.258} & \second{0.189} & \second{0.225} & 0.238 & 0.286 \\
\hline
\end{tabular}\par
\end{table*}

\section{Experiments}
\label{sec:exp}

After outlining the experimental setup (\secref{sec:exp_main}), we evaluate the forecasting accuracy and computational efficiency of \sysplus against PhaseFormer and twelve baselines (\secref{sec:exp_results}).
We then examine three core design questions: how the trend pathway reduces both trend and periodic errors (\secref{sec:exp_trend}), whether existing trend modules or non-stationary normalizations can substitute for it (\secref{sec:exp_branches}), and how each internal component of the trend pathway contributes to the gain (\secref{sec:exp_components}).
We illustrate the trend pathway on a single window (\secref{sec:exp_case}) and, finally, analyze the sensitivity of \sysplus to its structural hyperparameters (\secref{sec:exp_phase}).
Complete per-setting results are in \appref{app:full_results}, and code is available at \url{\codeurl}.

\begin{figure*}[t]

\centering
\includegraphics[width=\textwidth]{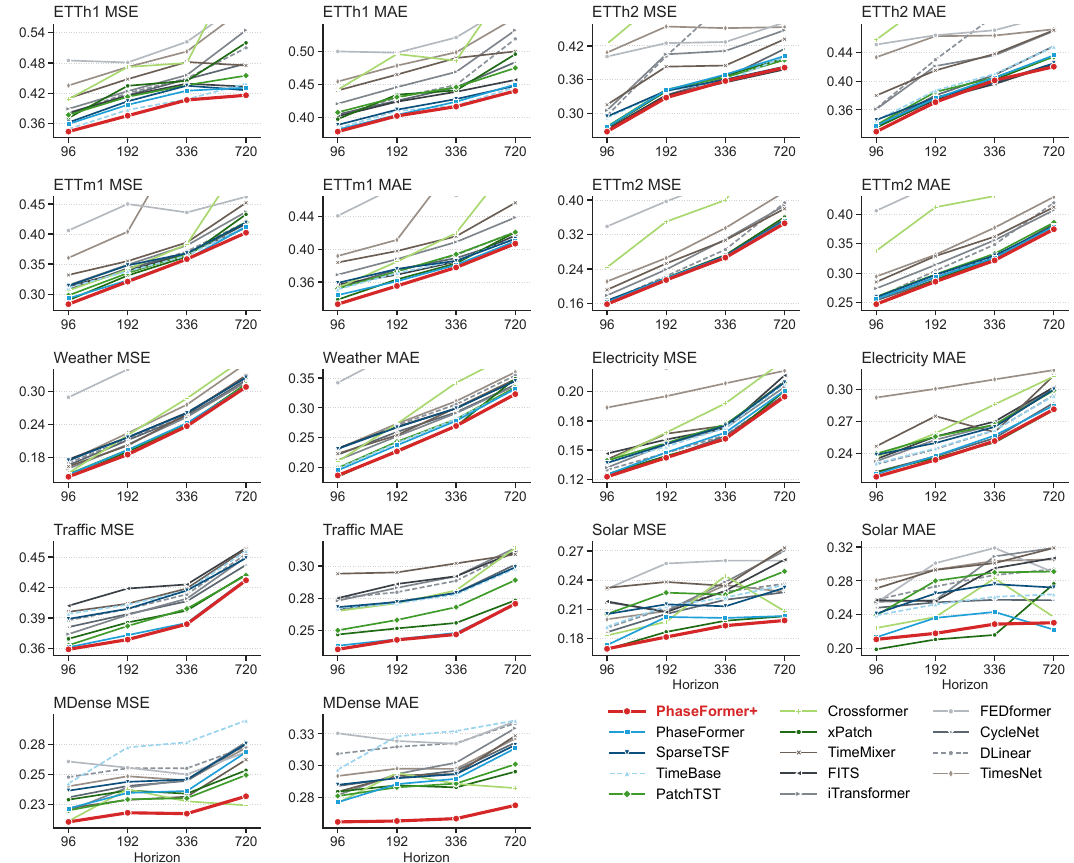}
\caption{MSE and MAE of \sysplus, PhaseFormer, and the twelve baselines at each horizon, with an input length of 720. Each pair of panels shows one dataset. Phase-based models are blue, patch-based models green, and the other models gray; \sysplus is red.}
\label{fig:exp_horizons}

\end{figure*}

\subsection{Setup}
\label{sec:exp_main}

\begin{figure*}[t]
    \centering
    \includegraphics[width=\textwidth]{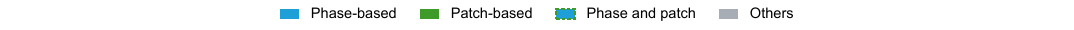}\\[2pt]
    \begin{subfigure}[t]{0.245\textwidth}
    \includegraphics[width=\linewidth]{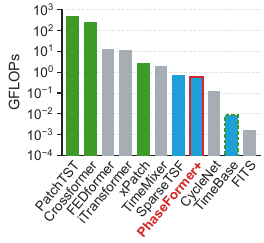}
    \caption{FLOPs on Traffic.}
    \label{fig:flops_params_a}
    \end{subfigure}\hfill
    \begin{subfigure}[t]{0.245\textwidth}
    \includegraphics[width=\linewidth]{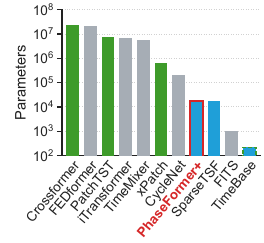}
    \caption{Parameters on Traffic.}
    \label{fig:flops_params_b}
    \end{subfigure}\hfill
    \begin{subfigure}[t]{0.245\textwidth}
    \includegraphics[width=\linewidth]{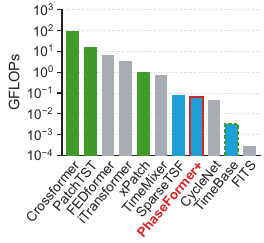}
    \caption{FLOPs on Electricity.}
    \label{fig:flops_params_c}
    \end{subfigure}\hfill
    \begin{subfigure}[t]{0.245\textwidth}
    \includegraphics[width=\linewidth]{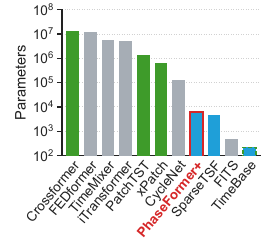}
    \caption{Parameters on Electricity.}
    \label{fig:flops_params_d}
    \end{subfigure}
    \caption{FLOPs per forecast and parameters of \sysplus and ten of the baselines, with an input length of 720 and a horizon of 96.}
    \label{fig:flops_params_visualization}
\end{figure*}

\fakeparagraph{Datasets and metrics}
We conduct experiments on nine long-term forecasting benchmarks spanning diverse balances of periodic and trend variation (\secref{sec:mot_tokens}).
Eight are standard public datasets: \textit{ETTh1}, \textit{ETTh2}, \textit{ETTm1}, \textit{ETTm2}\footnote{\url{https://github.com/zhouhaoyi/ETDataset}}, \textit{Weather}\footnote{\url{https://www.bgc-jena.mpg.de/wetter/}}, \textit{Electricity}\footnote{\url{https://archive.ics.uci.edu/ml/datasets}}, \textit{Traffic}\footnote{\url{https://pems.dot.ca.gov/}}, and \textit{Solar}\footnote{\url{https://www.nrel.gov/grid/solar-power-data.html}}.
We additionally include \textit{MDense}, which records hourly traffic intensity across 30 measurement points in Madrid~\citep{medrano2020spatio}\footnote{\url{https://github.com/rdemedrano/crann_traffic}} following the GIFT-Eval benchmark~\citep{aksu2024giftevalbenchmarkgeneraltime}.
Dataset statistics are summarized in \tabref{tab:dataset_details}, with preprocessing details in \appref{app:datasets}.
Chronological train/validation/test splits follow prior work~\citep{nie2023patchtst, zhang2023crossformer, huang2025timebase, lai2018energy, shao2024exploring}.
We assess forecasting \textbf{accuracy} using mean squared error (MSE) and mean absolute error (MAE), averaged over three random seeds, and \textbf{efficiency} using floating-point operations (FLOPs) per forecast and parameter count (Params).

\fakeparagraph{Baselines and implementation}
\label{sec:ext_setup}
We compare \sysplus with PhaseFormer~\citep{niu2026phaseformer} and twelve supervised baselines covering three main architectural families: Transformer-based models including patch-based PatchTST~\citep{nie2023patchtst} and Crossformer~\citep{zhang2023crossformer}, variate-level iTransformer~\citep{liu2023itransformer}, and frequency-domain FEDformer~\citep{zhou2022fedformer}; lightweight models including phase-based SparseTSF~\citep{lin2024sparsetsf}, hybrid patch--phase TimeBase~\citep{huang2025timebase}, and spectral FITS~\citep{fits2024}; and decomposition or period-aware models including DLinear~\citep{zeng2023dlinear}, TimeMixer~\citep{timemixer24}, CycleNet~\citep{lin2024cyclenet}, TimesNet~\citep{wu2023timesnet}, and the exponential-decomposition dual-stream xPatch~\citep{xpatch2025}.
To align with efficiency-oriented benchmarks~\citep{huang2025timebase, lin2024sparsetsf, fits2024} under a shared long-context protocol, we fix the look-back length to $L=720$ and evaluate horizons $H\in\{96,192,336,720\}$.
All models use their official implementations and recommended configurations aligned with~\citep{huang2025timebase} and are trained under the same protocol.
\sysplus is trained with Adam, using early stopping on the validation loss (patience 8).
Its trend pathway is initialized to a flat extrapolation at the last cycle level $m_K$, and the gate to $g_0$ shared by both components ($\omega_\Delta=0$); training details and the search ranges are in \appref{app:la_config}.

\subsection{Accuracy and Efficiency of \sysplus{}}
\label{sec:exp_results}
\label{sec:exp_efficiency}

\begin{figure*}[t]
\centering
\begin{subfigure}[t]{2.25in}
\includegraphics{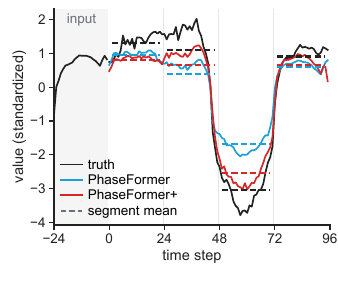}
\caption{Projection illustration on ETTm1 ($H=96$).}
\label{fig:exp_trend_split_a}
\end{subfigure}\hfill
\begin{subfigure}[t]{2.05in}
\includegraphics{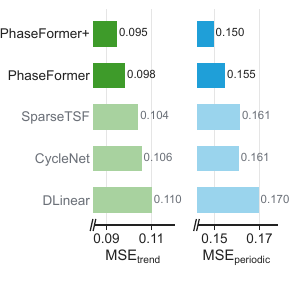}
\caption{Natural-day average over 18 settings.}
\label{fig:exp_trend_split_b}
\end{subfigure}\hfill
\begin{subfigure}[t]{2.75in}
\includegraphics{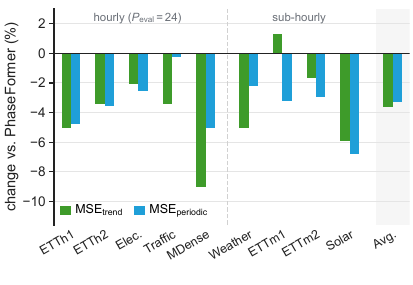}
\caption{Natural-day change vs.\ PhaseFormer.}
\label{fig:exp_trend_split_c}
\end{subfigure}
\caption{Trend and periodic errors of \sysplus and PhaseFormer under natural daily periods ($P_{\mathrm{eval}}=24$ for hourly, $96$ for 15-min, and $144$ for 10-min series). (a)~Illustration of the orthogonal decomposition on one ETTm1 test window with 24-step segments; dashed lines mark the segment means. (b)~Natural-day average errors over the 18 settings; axes do not start at zero and reference bars are lighter. (c)~Per-dataset relative changes averaged over $H=96$ and $H=192$, grouped into hourly and sub-hourly benchmarks.}
\label{fig:exp_trend_split}
\end{figure*}

\fakeparagraph{Accuracy}
\tabref{tab:main_results} reports the forecasting errors averaged over the four horizons, and \figref{fig:exp_horizons} shows the horizon-wise trajectories.
\sysplus achieves the lowest average MSE on all nine benchmarks, including a 0.001 margin on Electricity over CycleNet and xPatch (0.157 vs.\ 0.158), and the lowest average MAE on all nine.
Across individual horizons, \sysplus ranks first in MSE on 30 of the 36 settings and within the top two on all 36, and first in MAE on 27 settings and within the top two on 35.
\sysplus outperforms every baseline in both MSE and MAE under a one-sided Wilcoxon signed-rank test~\citep{wilcoxon1945individual} over the 36 settings ($p<2\times10^{-5}$, Holm-corrected~\citep{holm1979simple}; \appref{app:seed_sd}).
Relative to PhaseFormer, \sysplus reduces the MSE averaged across the 36 settings by 3.2\% and the MAE by 2.8\%, improving MSE on every dataset and on 35 of the 36 settings.
Compared with the lightweight baselines TimeBase and SparseTSF, \sysplus achieves lower MSE on every benchmark, reducing MSE by 6.3\% to 7.9\% on Electricity and Traffic (with 321 and 862 variables) and by 19\% and 12\% on MDense, respectively.

\fakeparagraph{Efficiency}
\figref{fig:flops_params_visualization} compares the per-forecast FLOPs and parameter counts of \sysplus and ten of the baselines on Traffic and Electricity at $H=96$, with all nine datasets in \appref{app:efficiency} and a hardware-level comparison in \appref{app:hardware}.
Compared with the Transformer baselines it outperforms, \sysplus requires orders of magnitude less computation: on Traffic, it uses 18.2K parameters ($417\times$ fewer than PatchTST) and 565.2 MFLOPs (99.9\% fewer FLOPs); on Electricity, it requires 6.1K parameters and 62.5 MFLOPs.
Across the lightweight baselines, \sysplus also uses fewer FLOPs than SparseTSF on eight of the nine datasets and $12\times$--$20\times$ fewer parameters than CycleNet on Traffic and Electricity, whereas ultra-compact models such as TimeBase and FITS trade capacity for notably higher forecasting errors (\tabref{tab:main_results}).
xPatch, the closest baseline in accuracy, has about 0.63M parameters on every dataset, $35\times$ and $104\times$ more than \sysplus on Traffic and Electricity, and uses 2.77 and 1.03 GFLOPs there ($4.9\times$ and $16.5\times$ more).
On Traffic and Electricity at $H=96$, the trend pathway and gate add only 113 and 705 parameters, respectively, accounting for under 0.4\% of total FLOPs (0.12\% and 0.35\%; \tabref{tab:params_flops_details}).

\subsection{Trend and Periodic Error Analysis}
\label{sec:exp_trend}

Because the trend pathway models cycle-level evolution directly while resolving the level--shape conflict in the shared predictor (\secref{sec:mot_routing}, \thmref{thm:readout_decoupling}), it should reduce both trend and periodic errors.
We verify both effects by decomposing the forecasting MSE into its orthogonal trend and periodic components.

\fakeparagraph{Error decomposition}
Let $y$ and $\hat y$ denote the ground-truth future and the forecast of a test window in the standardized units of the dataset.
Using the orthogonal projections of \equref{eq:projections}, we define the \emph{trend error} and \emph{periodic error} as
\begin{equation}
\begin{gathered}
\mathrm{MSE}_{\mathrm{trend}}=\tfrac1H\big\|\Pi_{\ell}(\hat y-y)\big\|^2,\\
\mathrm{MSE}_{\mathrm{periodic}}=\tfrac1H\big\|\Pi_s(\hat y-y)\big\|^2,
\end{gathered}
\label{eq:mse_split}
\end{equation}
each averaged over all test windows and channels.
By \equref{eq:error_split}, the two components sum exactly to the overall error $\mathrm{MSE}_{\mathrm{total}}$.
To align the decomposition with physical daily cycles, we set $P_{\mathrm{eval}}$ to each dataset's natural daily period $P_0$: $P_{\mathrm{eval}}=24$ on the five hourly benchmarks, $P_{\mathrm{eval}}=96$ on 15-minute ETTm1 and ETTm2, and $P_{\mathrm{eval}}=144$ on 10-minute Weather and Solar. Whenever $P_{\mathrm{eval}}$ does not divide $H$, $\Pi_{\ell}$ averages over contiguous $P_{\mathrm{eval}}$-step blocks and the remaining $(H\bmod P_{\mathrm{eval}})$-step tail (a single 96-step horizon block at $H=96$, and blocks of 144 and 48 steps at $H=192$), while $\Pi_s=I_H-\Pi_{\ell}$ captures the orthogonal within-block shape.
As illustrated in \figref{fig:exp_trend_split_a} on 24-step segments, $\mathrm{MSE}_{\mathrm{trend}}$ measures the squared discrepancy between predicted and true cycle means, while $\mathrm{MSE}_{\mathrm{periodic}}$ captures the remaining within-cycle shape error.
The 24-step segment-level decomposition ($\mathrm{MSE}_{\mathrm{level}}^{(24)}$) is also reported in \tabref{tab:trend_setting} for comparison across folding scales.

\fakeparagraph{Protocol}
In this section and \secref{sec:exp_branches}, PhaseFormer is the phase-only baseline from \tabref{tab:main_results} (\appref{app:baselines}).
To contextualize level-forecasting accuracy, we include three reference models that handle trends through distinct mechanisms: DLinear~\citep{zeng2023dlinear} (moving-average trend--remainder decomposition), SparseTSF (sparse cross-cycle linear mapping), and CycleNet~\citep{lin2024cyclenet} (learned recurrent cycles).
All five models are evaluated on aligned per-window test forecasts across 18 settings spanning all nine benchmarks at $H\in\{96,192\}$, under the protocol of \appref{app:baselines}.

\fakeparagraph{Results}
Under natural daily periods (\figref{fig:exp_trend_split_b}, \tabref{tab:trend_setting_daily}), \sysplus reduces $\mathrm{MSE}_{\mathrm{trend}}$ by 3.6\% (0.098 to 0.095) and $\mathrm{MSE}_{\mathrm{periodic}}$ by 3.3\% (0.155 to 0.150) on average relative to PhaseFormer, achieving the lowest $\mathrm{MSE}_{\mathrm{total}}$ on all 18 settings.
Relative to SparseTSF, PhaseFormer lowers daily $\mathrm{MSE}_{\mathrm{trend}}$ by 5.6\% and \sysplus by 9.1\%.

The contrast between hourly and sub-hourly regimes in \figref{fig:exp_trend_split_c} reflects the folding structure (\secref{subsec:phase-representation}).
On the five hourly benchmarks ($P_{\mathrm{eval}}=P_0=24$), where daily cycle levels are separated from within-day shape, \sysplus reduces daily $\mathrm{MSE}_{\mathrm{trend}}$ across all ten settings by 4.4\% on average, outpacing the 3.0\% reduction in $\mathrm{MSE}_{\mathrm{periodic}}$.
On the four sub-hourly benchmarks ($P\mid P_0$), daily $\mathrm{MSE}_{\mathrm{trend}}$ falls by 2.5\% and $\mathrm{MSE}_{\mathrm{periodic}}$ by 3.8\%, tracking the share of daily level variance of each dataset (\figref{fig:token_energy_a}). Weather and ETTm2 show larger daily trend gains, whereas on ETTm1 and Solar divisor folding places the slow intra-day segment envelope alongside multi-day levels in $m$, so the improvement registers primarily in daily $\mathrm{MSE}_{\mathrm{periodic}}$ (\tabsref{tab:trend_setting_daily}{tab:trend_setting}).
Even on hourly series, periodic error improves alongside trend error because separate gate weights resolve the level--shape conflict in the shared predictor (\thmref{thm:readout_decoupling}), while the gate weight $g_s$ allows the trend basis to refine within-cycle tilt and curvature (\secref{sec:ext_init}).

\begin{figure}[t]
\centering
\includegraphics[width=\linewidth]{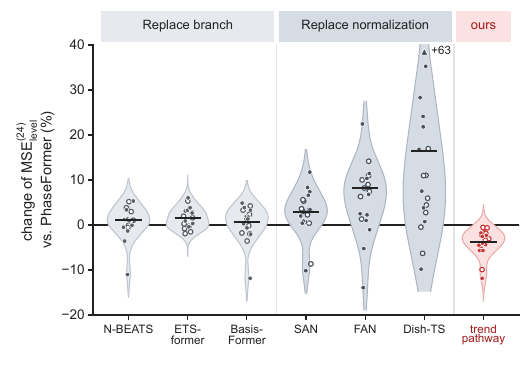}
\caption{Change of 24-step segment-level error $\mathrm{MSE}_{\mathrm{level}}^{(24)}$ relative to PhaseFormer over the 18 settings. Filled dots are hourly settings, open dots sub-hourly ones, and ticks averages.}
\label{fig:exp_trend_branches}
\end{figure}
\begin{figure*}[t]
\centering
\begin{subfigure}[t]{0.49\textwidth}
\includegraphics[width=\linewidth]{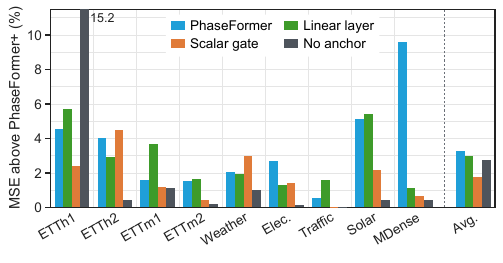}
\caption{MSE above \sysplus on each dataset, averaged over the horizons.}
\label{fig:exp_ablation_a}
\end{subfigure}\hfill
\begin{subfigure}[t]{0.49\textwidth}
\includegraphics[width=\linewidth]{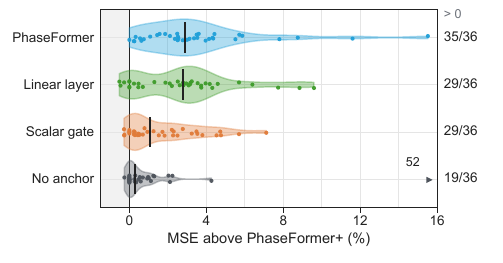}
\caption{MSE above \sysplus over the settings (dots), with its median (tick).}
\label{fig:exp_ablation_b}
\end{subfigure}
\caption{Ablation of the trend pathway with four variants: PhaseFormer, linear layer, scalar gate, and no anchor.}
\label{fig:exp_ablation}
\end{figure*}
\subsection{Comparison with Trend Branches and Normalizations}
\label{sec:exp_branches}

We next test whether existing trend modules or non-stationary normalizations can replace our trend pathway.
We evaluate two classes of alternatives on the phase pathway: attaching three established trend branches in place of our trend pathway, and replacing RevIN with three normalizations that explicitly forecast horizon statistics.

\fakeparagraph{Protocol}
Unlike the standalone references in \secref{sec:exp_trend}, each trend branch is attached directly to PhaseFormer as $\hat y=\mathrm{PhaseFormer}(x)+\mathrm{branch}(x)$.
Each branch pools the input window into its cycle means, anchors them at the last observed value, and applies its respective trend architecture: the polynomial trend stack of N-BEATS~\citep{oreshkin2020nbeats}, the damped exponential-smoothing level--growth module of ETSformer~\citep{woo2022etsformer}, and the cross-attention smooth-basis predictor of BasisFormer~\citep{ni2023basisformer}; a zero-initialized head or per-channel gate starts every branch from the PhaseFormer forecast.
Following \tabref{tab:trend_setting}, we compare all plug-in alternatives using the 24-step segment-level error $\mathrm{MSE}_{\mathrm{level}}^{(24)}$ (which equals daily $\mathrm{MSE}_{\mathrm{trend}}$ on the five hourly benchmarks) together with $\mathrm{MSE}_{\mathrm{total}}$.
For the normalization baselines, we replace the RevIN layer of PhaseFormer with SAN~\citep{liu2023san} (slice-wise mean and standard-deviation forecasting), FAN~\citep{ye2024fan} (dominant-frequency extraction and forecasting), and Dish-TS~\citep{fan2023dishts} (horizon level and scale prediction), using their official code and the same validation tuning (\appref{app:baselines}).

\fakeparagraph{Results}
As shown in \figref{fig:exp_trend_branches} (\tabsref{tab:branch_setting}{tab:norm_setting}), attaching the three external trend branches directly to PhaseFormer increases $\mathrm{MSE}_{\mathrm{level}}^{(24)}$ by 0.7\% to 1.5\% and $\mathrm{MSE}_{\mathrm{total}}$ by 0.8\% to 1.4\% on average across the 18 settings, whereas \sysplus reduces $\mathrm{MSE}_{\mathrm{level}}^{(24)}$ by 3.8\% and $\mathrm{MSE}_{\mathrm{total}}$ by 3.4\%, with a similar gap on the 10 hourly settings (where \sysplus lowers $\mathrm{MSE}_{\mathrm{level}}^{(24)}$ by 4.4\% versus $-0.3\%$ to $+2.5\%$ for the external branches).
A parallel trend module alone is insufficient: these branches anchor on the last observation and fuse with at most one scalar weight per channel, whereas \sysplus anchors on the last cycle level $m_K$, reads the level token through a compact state, and fuses cycle levels and cycle shapes with separate weights (\secref{sec:ext_level}, \secref{sec:ext_init}).

Replacing RevIN with forecast-aware normalizations degrades accuracy further: SAN, FAN, and Dish-TS increase $\mathrm{MSE}_{\mathrm{level}}^{(24)}$ by 2.9\%, 8.2\%, and 16.4\%, and $\mathrm{MSE}_{\mathrm{total}}$ by 3.7\%, 9.1\%, and 10.3\%, respectively.
These modules also incur substantial overhead: at $H=96$, the statistics network of SAN alone contains 0.82M parameters on Traffic and 0.78M on Electricity (0.78M--0.84M across all 18 settings; \appref{app:branches}), compared with 113 and 705 parameters for the trend pathway and gate of \sysplus on Traffic and Electricity (\secref{sec:exp_results}).

The trend pathway relies on three elements: the anchor $m_K$, which carries the last cycle level and improves shrinkage under drift; a low-dimensional state on the level token $m$ (\thmref{thm:trend_stat}, \corref{cor:dep_variance}); and a gate whose separate weights resolve the level--shape conflict in the shared predictor (\lemmaref{lem:gate_subopt}, \thmref{thm:readout_decoupling}).
We next isolate each element by ablation.

\subsection{Ablation Study of the Trend Pathway}
\label{sec:exp_components}

To verify that each of these elements contributes, we compare \sysplus against four variants across all 36 settings:
\begin{enumerate}
    \item \emph{PhaseFormer} (\tabref{tab:main_results}), the phase pathway alone.
    \item \emph{Linear layer}, which replaces the low-dimensional state on the level token with a single linear layer over the full input window to predict the change from the anchor $m_K$.
    \item \emph{Scalar gate}, which fixes $\omega_\Delta=0$ ($g_\ell=g_s$) so that cycle levels and cycle shapes share the same fusion weight.
    \item \emph{No anchor}, which drops $m_K$ from \equref{eq:trend_forecast}, so the trend forecast $\Psi_H(\Gamma t+c_\Gamma)$ rebuilds the level from $t$ alone.
\end{enumerate}

Each of the last three variants removes one element, starts from the initial forecast of \sysplus except that No anchor starts from the window mean, and keeps the configuration of \sysplus on all 36 settings.

As summarized in \figref{fig:exp_ablation} and \tabref{tab:ablation_setting}, replacing the low-dimensional state with a linear layer raises average MSE on all nine datasets, scalar gating raises it on eight of nine, and removing the anchor matches or worsens \sysplus on all nine datasets (35 of 36 settings).

\fakeparagraph{Low-dimensional state}
The linear-layer variant increases the overall MSE by 3.0\%, nearly matching the 3.3\% MSE increase of PhaseFormer over \sysplus, and trails \sysplus on 29 of the 36 settings, raising average MSE on all nine benchmarks.
Moreover, the linear layer requires $720H$ weights (69{,}120 at $H=96$), compared with only 113 and 705 parameters for the entire trend pathway and gate on Traffic and Electricity (\secref{sec:exp_results}).
A much larger map over the raw window is therefore both heavier and less accurate than a compact state on the level token. By \thmref{thm:trend_stat} and \corref{cor:dep_variance}, projecting the level forecast onto a low-rank horizon basis lowers dependent-sample estimation variance, while operating on $m$ reduces input degrees of freedom and lag-wise overfitting relative to unconstrained full-window linear regression, which accounts for the persistent 2.8\%--3.5\% overall MSE gap across all four horizons (\tabref{tab:ablation_setting}).

\fakeparagraph{Level and shape weights}
The scalar-gate variant increases the overall MSE by 1.7\%, trailing \sysplus on 29 of the 36 settings and raising average MSE on eight of the nine datasets.
On homogeneous periodic series where level and shape dynamics share similar weights, scalar gating suffices. When the two subspaces diverge, as on drifting hourly ETTh1 and ETTh2 or sub-hourly Weather where the trend pathway adds within-segment curvature, separate weights lower MSE (\tabref{tab:ablation_setting}), matching the scalar-gate penalty of \lemmaref{lem:gate_subopt} and the scalar-gate barrier of \thmref{thm:readout_decoupling}.

\fakeparagraph{Anchor}
Removing the anchor increases the overall MSE by 2.8\% (\appref{app:ablation}).
This reflects the shrinkage advantage of anchoring under level drift and its bounded initial level risk at zero parameter cost (\thmref{thm:trend_stat}).

\subsection{Case Study}
\label{sec:exp_case}

\begin{figure}[t]
\centering
\includegraphics[width=\linewidth]{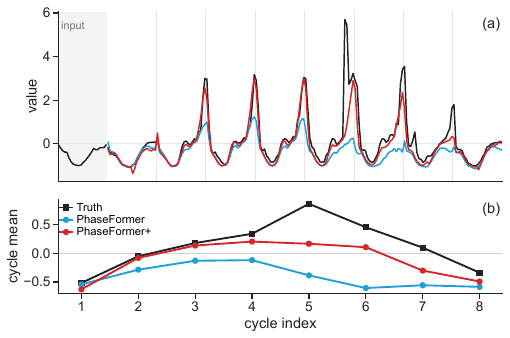}
\caption{One test window of Traffic ($H=192$, channel~149): (a)~the last cycle of the input, the truth, and the two forecasts; (b)~their cycle means.}
\label{fig:case_study}
\end{figure}

Before turning to the hyperparameters, we examine one Traffic window ($H=192$) on which the daily level rises and falls over the horizon.
PhaseFormer keeps the level of the last cycles and drifts below the observed one, whereas \sysplus follows the rise and the fall (\figref{fig:case_study}); the mean absolute error of the cycle means falls from 0.53 to 0.24 in standardized units, and the trend error is lower on 96\% of the 862 channels.
Across the full Traffic-192 test set, this level tracking consistently lowers window-level trend error by 7.6\% at the median, complementing the multi-setting averages reported in \secref{sec:exp_trend}.

\subsection{Sensitivity Analysis}
\label{sec:exp_phase}
\begin{figure*}[t]
\centering
\begin{subfigure}[t]{1.4in}
\centering
\includegraphics{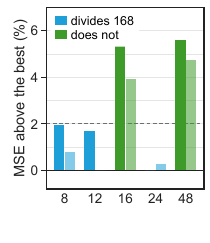}
\caption{Phase length $P$ on Traffic.}
\label{fig:exp_supplement_a}
\end{subfigure}\hfill
\begin{subfigure}[t]{1.4in}
\centering
\includegraphics{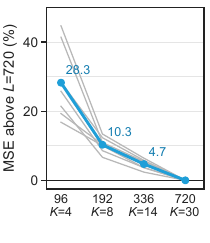}
\caption{Input length $L$.}
\label{fig:exp_supplement_b}
\end{subfigure}\hfill
\begin{subfigure}[t]{1.4in}
\centering
\includegraphics{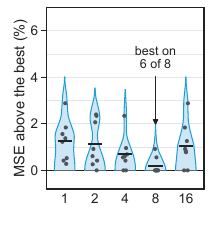}
\caption{Number of routers $M$.}
\label{fig:exp_supplement_c}
\end{subfigure}\hfill
\begin{subfigure}[t]{1.4in}
\centering
\includegraphics{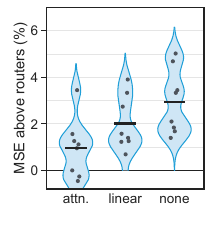}
\caption{Interaction across phases.}
\label{fig:exp_supplement_d}
\end{subfigure}\hfill
\begin{subfigure}[t]{1.4in}
\centering
\includegraphics{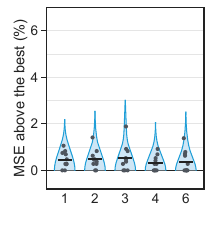}
\caption{State dimension $r$.}
\label{fig:exp_supplement_e}
\end{subfigure}
\caption{Sensitivity of \sysplus, with one hyperparameter changed at a time. (a)~Left bars $H=96$, right bars $H=336$. (b)~Gray lines are the settings and the blue line their mean. (c)--(e)~Each violin depicts the distribution over the settings, whose values are the dots and whose mean is the black tick.}
\label{fig:exp_supplement}
\end{figure*}

The efficiency of \sysplus rests on four structural hyperparameters that govern its token geometry and pathway capacity: the phase length $P$, the input length $L$, the number of routers $M$ (and cross-phase interaction mechanism), and the trend state dimension $r$.
We examine each factor by varying one hyperparameter at a time, with the rest fixed.

\fakeparagraph{Protocol}
All sensitivity studies are conducted at $H\in\{96,336\}$: we vary the phase length $P$ on Traffic; the input length $L$, number of routers $M$, and cross-phase interaction mechanism on Traffic, Electricity, Weather, and MDense; and the state dimension $r$ on Weather, ETTh2, ETTm2, Traffic, and MDense.
\figref{fig:exp_supplement} reports the relative MSE increase of each candidate over the best candidate of its setting, except in (b) where $L=720$ serves as the reference and in (d) where the router mechanism serves as the reference.

\fakeparagraph{Phase length}
Traffic exhibits a daily period of 24 steps and a weekly period of 168 steps.
Phase lengths that divide the weekly period (8, 12, and 24) all remain within 2.0\% of the optimum at both horizons ($P=24$ at $H=96$, and $P=12$ at $H=336$, where $P=24$ lies within 0.3\% of the best; \figref{fig:exp_supplement_a}).
By contrast, phase lengths of 16 and 48 do not divide 168 and raise MSE by 5.0\% and 5.2\% on average because each phase returns to the same weekly offset only every two weeks.
Effective folding therefore requires $P$ to divide the dominant period, avoiding the aliasing that halves the effective weekly repetitions at $P\in\{16,48\}$ (\appref{app:proof_folding}).

\fakeparagraph{Input length}
Longer look-back windows consistently improve accuracy across all eight settings (\figref{fig:exp_supplement_b}): shortening the input from 720 to 336, 192, and 96 steps raises the MSE by 4.7\%, 10.3\%, and 28.3\% on average.
Additional cycles enrich both the phase tokens and the level token, while the computational cost scales only linearly with $L$ (\secref{sec:complexity}).

\fakeparagraph{Interaction across phases}
A small number of routers captures cross-phase dependencies: varying $M$ from 1 to 16 alters the MSE of any setting by at most 2.9\% (\figref{fig:exp_supplement_c}). Replacing the routers with full self-attention across all phases, a linear mixing layer, or no cross-phase interaction increases the average MSE by 1.0\%, 2.0\%, and 2.9\%, respectively (\figref{fig:exp_supplement_d}), showing that low-rank routing is both more efficient and better regularized than dense mixing.

\fakeparagraph{Trend pathway hyperparameters}
Because the state dimension is free only in the learned-basis form, we vary $r$ from 1 to 6 under that form (\figref{fig:exp_supplement_e}).
Across this range, the MSE of a setting varies by only 0.8\% on average and at most 1.4\%, with no single value dominating and $r=1$ already within 0.5\% of the best on average (\tabref{tab:hyper_trend}).
Under \thmref{thm:trend_stat}, a low-rank trend state already captures the level changes with low estimation variance, explaining this insensitivity.
\tabref{tab:hyper_trend} summarizes single-factor perturbations of the remaining trend-pathway choices.
Switching between the fixed and learned basis shifts the MSE by 0.65\% in median (1.1\% mean), and varying $g_0\in[0.01,0.5]$ keeps the median shift within 0.56\%--1.2\% (1.3\%--1.7\% mean), with $g_0=0.5$ yielding the smallest 0.56\% median shift (\tabref{tab:hyper_trend}).
Toggling gate sharing has the largest average impact (2.1\% mean shift), with negligible effect on Traffic ($-0.2\%$ to $+0.3\%$) and larger gains from per-channel gates on more heterogeneous benchmarks such as Weather and ETTh2 (\lemmaref{lem:gate_subopt}).

In practice, choosing $P$ to divide the dominant period with a long look-back window matters most, while $M$ and $r$ are insensitive once set to small values.

\section{Conclusion}
\label{sec:conclusion}

We presented \sysplus, a forecasting model that separates periodicity and trend within a shared phase-aligned representation.
Folding the input window into cycles and phases yields phase tokens for recurring patterns and a level token for cycle-level evolution.
Our theoretical analysis shows why this decomposition, combined with an anchored low-rank trend pathway and a learnable fusion gate, lowers estimation variance and resolves the level--shape conflict in the shared predictor within a lightweight architecture.

Across nine benchmarks, \sysplus matches or outperforms both heavy Transformers and lightweight forecasters while adding minimal parameters to PhaseFormer.
It lowers both trend and periodic errors on datasets where plug-in trend branches and forecast-aware normalizations degrade accuracy.

\fakeparagraph{Limitations and future work}
\sysplus forecasts channels independently, folds each series with a single phase length, and uses a static input-independent gate.
Extending the framework to capture cross-channel dependencies, multiple interacting or irregular periods, and input-dependent gating is left to future work.

\ifCLASSOPTIONcompsoc
\section*{Acknowledgments}
\else
\section*{Acknowledgment}
\fi
This work was partially supported by the National Natural Science Foundation of China (NSFC) (Grant Nos. 62602035, 62425202, 62336003), the Beijing Natural Science Foundation (Z230001), the Fundamental Research Funds for the Central Universities No. JK2024-03, the Didi Collaborative Research Program, the State Key Laboratory of Complex \& Critical Software Environment (SKLCCSE). Large language models were used for polishing the writing, grammar checking, and proofreading.

\bibliographystyle{IEEEtran}
\bibliography{references}

\begin{thebibliography}{10}
\providecommand{\url}[1]{#1}
\csname url@samestyle\endcsname
\providecommand{\newblock}{\relax}
\providecommand{\bibinfo}[2]{#2}
\providecommand{\BIBentrySTDinterwordspacing}{\spaceskip=0pt\relax}
\providecommand{\BIBentryALTinterwordstretchfactor}{4}
\providecommand{\BIBentryALTinterwordspacing}{\spaceskip=\fontdimen2\font plus
\BIBentryALTinterwordstretchfactor\fontdimen3\font minus
  \fontdimen4\font\relax}
\providecommand{\BIBforeignlanguage}[2]{{%
\expandafter\ifx\csname l@#1\endcsname\relax
\typeout{** WARNING: IEEEtran.bst: No hyphenation pattern has been}%
\typeout{** loaded for the language `#1'. Using the pattern for}%
\typeout{** the default language instead.}%
\else
\language=\csname l@#1\endcsname
\fi
#2}}
\providecommand{\BIBdecl}{\relax}
\BIBdecl

\bibitem{niu2026phaseformer}
Y.~Niu, J.~Deng, and Y.~Tong, ``{PhaseFormer}: From patches to phases for
  efficient and effective time series forecasting,'' in \emph{International
  Conference on Learning Representations (ICLR)}, 2026.

\bibitem{deng2026failures}
J.~Deng, Y.~Niu, Y.~Pan, Z.~Shao, Q.~Luo, and Y.~Tong, ``Failures reveal what
  metrics miss: An evidence-driven agent for recursive refinement of {ECG}
  classifiers,'' \emph{arXiv preprint arXiv:2607.24419}, 2026.

\bibitem{wang2026survey}
Y.~Wang, H.~Wu, J.~Dong, Y.~Liu, C.~Wang, M.~Long, and J.~Wang, ``Deep time
  series models: A comprehensive survey and benchmark,'' \emph{IEEE
  Transactions on Pattern Analysis and Machine Intelligence (TPAMI)}, vol.~48,
  no.~10, pp. 11\,642--11\,662, 2026.

\bibitem{zhou2021informer}
H.~Zhou, S.~Zhang, J.~Peng, S.~Zhang, J.~Li, H.~Xiong, and W.~Zhang,
  ``Informer: Beyond efficient transformer for long sequence time-series
  forecasting,'' in \emph{AAAI Conference on Artificial Intelligence (AAAI)},
  vol.~35, no.~12, 2021, pp. 11\,106--11\,115.

\bibitem{liu2021pyraformer}
S.~Liu, H.~Yu, C.~Liao, J.~Li, W.~Lin, A.~X. Liu, and S.~Dustdar, ``Pyraformer:
  Low-complexity pyramidal attention for long-range time series modeling and
  forecasting,'' in \emph{International Conference on Learning Representations
  (ICLR)}, 2022.

\bibitem{nie2023patchtst}
Y.~Nie, N.~H. Nguyen, P.~Sinthong, and J.~Kalagnanam, ``A time series is worth
  64 words: Long-term forecasting with transformers,'' in \emph{International
  Conference on Learning Representations (ICLR)}, 2023.

\bibitem{liu2023itransformer}
Y.~Liu, T.~Hu, H.~Zhang, H.~Wu, S.~Wang, L.~Ma, and M.~Long, ``{iTransformer}:
  Inverted transformers are effective for time series forecasting,'' in
  \emph{International Conference on Learning Representations (ICLR)}, 2024.

\bibitem{zhang2023crossformer}
Y.~Zhang and J.~Yan, ``Crossformer: Transformer utilizing cross-dimension
  dependency for multivariate time series forecasting,'' in \emph{International
  Conference on Learning Representations (ICLR)}, 2023.

\bibitem{fits2024}
Z.~Xu, A.~Zeng, and Q.~Xu, ``{FITS}: Modeling time series with 10k
  parameters,'' in \emph{International Conference on Learning Representations
  (ICLR)}, 2024.

\bibitem{lin2026sparsetsf}
S.~Lin, W.~Lin, W.~Wu, H.~Chen, and C.~L.~P. Chen, ``{SparseTSF}: Lightweight
  and robust time series forecasting via sparse modeling,'' \emph{IEEE
  Transactions on Pattern Analysis and Machine Intelligence (TPAMI)}, vol.~48,
  no.~1, pp. 170--183, 2026.

\bibitem{huang2025timebase}
Q.~Huang, Z.~Zhou, K.~Yang, Z.~Yi, X.~Wang, and Y.~Wang, ``{TimeBase}: The
  power of minimalism in efficient long-term time series forecasting,'' in
  \emph{International Conference on Machine Learning (ICML)}, 2025.

\bibitem{deng2024parsimony}
J.~Deng, F.~Ye, D.~Yin, X.~Song, I.~Tsang, and H.~Xiong, ``Parsimony or
  capability? {D}ecomposition delivers both in long-term time series
  forecasting,'' in \emph{Advances in Neural Information Processing Systems
  (NeurIPS)}, vol.~37, 2024, pp. 66\,687--66\,712.

\bibitem{lin2024sparsetsf}
S.~Lin, W.~Lin, W.~Wu, H.~Chen, and J.~Yang, ``{SparseTSF}: Modeling long-term
  time series forecasting with 1k parameters,'' in \emph{International
  Conference on Machine Learning (ICML)}, 2024.

\bibitem{wu2021autoformer}
H.~Wu, J.~Xu, J.~Wang, and M.~Long, ``Autoformer: Decomposition transformers
  with auto-correlation for long-term series forecasting,'' in \emph{Advances
  in Neural Information Processing Systems (NeurIPS)}, vol.~34, 2021, pp.
  22\,419--22\,430.

\bibitem{timemixer24}
S.~Wang, H.~Wu, X.~Shi, T.~Hu, H.~Luo, L.~Ma, J.~Y. Zhang, and J.~Zhou,
  ``{TimeMixer}: Decomposable multiscale mixing for time series forecasting,''
  in \emph{International Conference on Learning Representations (ICLR)}, 2024.

\bibitem{oreshkin2020nbeats}
B.~N. Oreshkin, D.~Carpov, N.~Chapados, and Y.~Bengio, ``{N-BEATS}: Neural
  basis expansion analysis for interpretable time series forecasting,'' in
  \emph{International Conference on Learning Representations (ICLR)}, 2020.

\bibitem{zeng2023dlinear}
A.~Zeng, M.~Chen, L.~Zhang, and Q.~Xu, ``Are transformers effective for time
  series forecasting?'' in \emph{AAAI Conference on Artificial Intelligence
  (AAAI)}, vol.~37, no.~9, 2023, pp. 11\,121--11\,128.

\bibitem{cleveland1990stl}
R.~B. Cleveland, W.~S. Cleveland, J.~E. McRae, and I.~Terpenning, ``{STL}: A
  seasonal-trend decomposition procedure based on loess,'' \emph{Journal of
  Official Statistics}, vol.~6, no.~1, pp. 3--73, 1990.

\bibitem{holt2004forecasting}
C.~C. Holt, ``Forecasting seasonals and trends by exponentially weighted moving
  averages,'' \emph{International Journal of Forecasting}, vol.~20, no.~1, pp.
  5--10, 2004.

\bibitem{winters1960forecasting}
P.~R. Winters, ``Forecasting sales by exponentially weighted moving averages,''
  \emph{Management Science}, vol.~6, no.~3, pp. 324--342, 1960.

\bibitem{hyndman2021fpp3}
R.~J. Hyndman and G.~Athanasopoulos, \emph{Forecasting: Principles and
  Practice}, 3rd~ed.\hskip 1em plus 0.5em minus 0.4em\relax Melbourne,
  Australia: OTexts, 2021.

\bibitem{smyl2020hybrid}
S.~Smyl, ``A hybrid method of exponential smoothing and recurrent neural
  networks for time series forecasting,'' \emph{International Journal of
  Forecasting}, vol.~36, no.~1, pp. 75--85, 2020.

\bibitem{zhou2022fedformer}
T.~Zhou, Z.~Ma, Q.~Wen, X.~Wang, L.~Sun, and R.~Jin, ``{FEDformer}: Frequency
  enhanced decomposed transformer for long-term series forecasting,'' in
  \emph{International Conference on Machine Learning (ICML)}, 2022.

\bibitem{lin2024cyclenet}
S.~Lin, W.~Lin, X.~Hu, W.~Wu, R.~Mo, and H.~Zhong, ``{CycleNet}: Enhancing time
  series forecasting through modeling periodic patterns,'' in \emph{Advances in
  Neural Information Processing Systems (NeurIPS)}, vol.~37, 2024, pp.
  106\,315--106\,345.

\bibitem{xpatch2025}
A.~Stitsyuk and J.~Choi, ``{xPatch}: Dual-stream time series forecasting with
  exponential seasonal-trend decomposition,'' in \emph{AAAI Conference on
  Artificial Intelligence (AAAI)}, vol.~39, no.~19, 2025, pp. 20\,601--20\,609.

\bibitem{challu2023nhits}
C.~Challu, K.~G. Olivares, B.~N. Oreshkin, F.~Garza~Ramirez,
  M.~Mergenthaler~Canseco, and A.~Dubrawski, ``{NHITS}: Neural hierarchical
  interpolation for time series forecasting,'' in \emph{AAAI Conference on
  Artificial Intelligence (AAAI)}, vol.~37, no.~6, 2023, pp. 6989--6997.

\bibitem{woo2022etsformer}
G.~Woo, C.~Liu, D.~Sahoo, A.~Kumar, and S.~Hoi, ``{ETSformer}: Exponential
  smoothing transformers for time-series forecasting,'' \emph{arXiv preprint
  arXiv:2202.01381}, 2022.

\bibitem{ni2023basisformer}
Z.~Ni, H.~Yu, S.~Liu, J.~Li, and W.~Lin, ``{BasisFormer}: Attention-based time
  series forecasting with learnable and interpretable basis,'' in
  \emph{Advances in Neural Information Processing Systems (NeurIPS)}, vol.~36,
  2023, pp. 71\,222--71\,241.

\bibitem{deng2024disentangling}
J.~Deng, X.~Chen, R.~Jiang, D.~Yin, Y.~Yang, X.~Song, and I.~W. Tsang,
  ``Disentangling structured components: Towards adaptive, interpretable and
  scalable time series forecasting,'' \emph{IEEE Transactions on Knowledge and
  Data Engineering (TKDE)}, vol.~36, no.~8, pp. 3783--3800, 2024.

\bibitem{kim2021reversible}
T.~Kim, J.~Kim, Y.~Tae, C.~Park, J.-H. Choi, and J.~Choo, ``Reversible instance
  normalization for accurate time-series forecasting against distribution
  shift,'' in \emph{International Conference on Learning Representations
  (ICLR)}, 2022.

\bibitem{nonstationarytrans2022}
Y.~Liu, H.~Wu, J.~Wang, and M.~Long, ``Non-stationary transformers: Exploring
  the stationarity in time series forecasting,'' in \emph{Advances in Neural
  Information Processing Systems (NeurIPS)}, 2022.

\bibitem{fan2023dishts}
W.~Fan, P.~Wang, D.~Wang, D.~Wang, Y.~Zhou, and Y.~Fu, ``{Dish-TS}: A general
  paradigm for alleviating distribution shift in time series forecasting,'' in
  \emph{AAAI Conference on Artificial Intelligence (AAAI)}, vol.~37, no.~6,
  2023, pp. 7522--7529.

\bibitem{liu2023san}
Z.~Liu, M.~Cheng, Z.~Li, Z.~Huang, Q.~Liu, Y.~Xie, and E.~Chen, ``Adaptive
  normalization for non-stationary time series forecasting: A temporal slice
  perspective,'' in \emph{Advances in Neural Information Processing Systems
  (NeurIPS)}, vol.~36, 2023, pp. 14\,273--14\,292.

\bibitem{ye2024fan}
W.~Ye, S.~Deng, Q.~Zou, and N.~Gui, ``Frequency adaptive normalization for
  non-stationary time series forecasting,'' in \emph{Advances in Neural
  Information Processing Systems (NeurIPS)}, vol.~37, 2024, pp.
  31\,350--31\,379.

\bibitem{liu2026disents}
Z.~Liu, J.~Yang, Q.~Mao, Y.~Zhao, M.~Cheng, Z.~Li, Q.~Liu, and E.~Chen,
  ``{DisenTS}: Disentangled channel evolving pattern modeling for multivariate
  time series forecasting,'' \emph{IEEE Transactions on Pattern Analysis and
  Machine Intelligence (TPAMI)}, vol.~48, no.~10, pp. 11\,808--11\,821, 2026.

\bibitem{leguen2023deep}
V.~Le~Guen and N.~Thome, ``Deep time series forecasting with shape and temporal
  criteria,'' \emph{IEEE Transactions on Pattern Analysis and Machine
  Intelligence (TPAMI)}, vol.~45, no.~1, pp. 342--355, 2023.

\bibitem{FreTS2023}
K.~Yi, Q.~Zhang, W.~Fan, S.~Wang, P.~Wang, H.~He, N.~An, D.~Lian, L.~Cao, and
  Z.~Niu, ``Frequency-domain mlps are more effective learners in time series
  forecasting,'' in \emph{Advances in Neural Information Processing Systems
  (NeurIPS)}, vol.~36, 2023, pp. 76\,656--76\,679.

\bibitem{PITS2024}
S.~Lee, T.~Park, and K.~Lee, ``Learning to embed time series patches
  independently,'' in \emph{International Conference on Learning
  Representations (ICLR)}, 2024.

\bibitem{wu2023timesnet}
H.~Wu, T.~Hu, Y.~Liu, H.~Zhou, J.~Wang, and M.~Long, ``{TimesNet}: Temporal
  2d-variation modeling for general time series analysis,'' in
  \emph{International Conference on Learning Representations (ICLR)}, 2023.

\bibitem{dai2024pdf}
T.~Dai, B.~Wu, P.~Liu, N.~Li, J.~Bao, Y.~Jiang, and S.-T. Xia, ``Periodicity
  decoupling framework for long-term series forecasting,'' in
  \emph{International Conference on Learning Representations (ICLR)}, 2024.

\bibitem{jia2023witran}
Y.~Jia, Y.~Lin, X.~Hao, Y.~Lin, S.~Guo, and H.~Wan, ``{WITRAN}: Water-wave
  information transmission and recurrent acceleration network for long-range
  time series forecasting,'' in \emph{Advances in Neural Information Processing
  Systems (NeurIPS)}, vol.~36, 2023, pp. 12\,389--12\,456.

\bibitem{lin2025tqnet}
S.~Lin, H.~Chen, H.~Wu, C.~Qiu, and W.~Lin, ``Temporal query network for
  efficient multivariate time series forecasting,'' in \emph{International
  Conference on Machine Learning (ICML)}, ser. PMLR, vol. 267, 2025, pp.
  37\,797--37\,814.

\bibitem{jaegle2021perceiver}
A.~Jaegle, F.~Gimeno, A.~Brock, O.~Vinyals, A.~Zisserman, and J.~Carreira,
  ``Perceiver: General perception with iterative attention,'' in
  \emph{International Conference on Machine Learning (ICML)}, 2021.

\bibitem{medrano2020spatio}
R.~de~Medrano and J.~L. Aznarte, ``A spatio-temporal attention-based
  spot-forecasting framework for urban traffic prediction,'' \emph{Applied Soft
  Computing}, vol.~96, p. 106615, 2020.

\bibitem{aksu2024giftevalbenchmarkgeneraltime}
T.~Aksu, G.~Woo, J.~Liu, X.~Liu, C.~Liu, S.~Savarese, C.~Xiong, and D.~Sahoo,
  ``{GIFT-Eval}: A benchmark for general time series forecasting model
  evaluation,'' \emph{{arXiv} preprint {arXiv}:2410.10393}, 2024.

\bibitem{lai2018energy}
G.~Lai, W.-C. Chang, Y.~Yang, and H.~Liu, ``Modeling long- and short-term
  temporal patterns with deep neural networks,'' in \emph{ACM SIGIR Conference
  on Research and Development in Information Retrieval (SIGIR)}, 2018, pp.
  95--104.

\bibitem{shao2024exploring}
Z.~Shao, F.~Wang, Y.~Xu, W.~Wei, C.~Yu, Z.~Zhang, D.~Yao, T.~Sun, G.~Jin,
  X.~Cao, G.~Cong, C.~S. Jensen, and X.~Cheng, ``Exploring progress in
  multivariate time series forecasting: Comprehensive benchmarking and
  heterogeneity analysis,'' \emph{IEEE Transactions on Knowledge and Data
  Engineering (TKDE)}, vol.~37, no.~1, pp. 291--305, 2025.

\bibitem{wilcoxon1945individual}
F.~Wilcoxon, ``Individual comparisons by ranking methods,'' \emph{Biometrics
  Bulletin}, vol.~1, no.~6, pp. 80--83, 1945.

\bibitem{holm1979simple}
S.~Holm, ``A simple sequentially rejective multiple test procedure,''
  \emph{Scandinavian Journal of Statistics}, vol.~6, no.~2, pp. 65--70, 1979.

\end{thebibliography}

\end{document}